\documentclass[10pt,twocolumn,letterpaper]{article}
\usepackage[T1]{fontenc}
\usepackage[pagenumbers]{cvpr}
\usepackage{microtype}
\usepackage{pifont}
\usepackage{multirow}
\usepackage{colortbl}
\renewcommand{\paragraph}[1]{\vspace{.5em}\noindent\textbf{#1}}
\newcommand{\cmark}{\ding{51}}
\newcommand{\xmark}{{\color{black!35}\ding{55}}}

\definecolor{cvprblue}{rgb}{0.21,0.49,0.74}
\usepackage[breaklinks,colorlinks,allcolors=cvprblue]{hyperref}

\hypersetup{
  pdftitle={ReSightDrive: Learning from Privileged Futures and Sample Disagreement in World-Action Models},
  pdfauthor={Yuhao Su, Boyang Jia, Wanjun Du, Jiawei Pan, Yang Li, Shunli Zhang}
}

\title{ReSightDrive: Learning from Privileged Futures\\
and Sample Disagreement in World-Action Models}

\author{%
  Yuhao Su\textsuperscript{1,2}\quad
  Boyang Jia\textsuperscript{2,\hyperlink{note.correspondence}{*}}\quad
  Wanjun Du\textsuperscript{1}\quad
  Jiawei Pan\textsuperscript{3,2}\quad
  Yang Li\textsuperscript{4}\quad
  Shunli Zhang\textsuperscript{1,\hyperlink{note.correspondence}{*}}\\[5pt]
  {\normalsize\textsuperscript{1}School of Software Engineering, Beijing Jiaotong University}\qquad
  {\normalsize\textsuperscript{2}SeeWay.ai Co., Ltd.}\\[2pt]
  {\normalsize\textsuperscript{3}School of Optoelectronics, Beijing Institute of Technology}\qquad
  {\normalsize\textsuperscript{4}Sixents Technology (Beijing) Co., Ltd.}%
}

\newcommand{\authornotes}{%
  \begingroup
  \renewcommand{\thefootnote}{\fnsymbol{footnote}}%
  \footnotetext[1]{\hypertarget{note.correspondence}{}Corresponding authors.}%
  \endgroup
}

\begin{document}
\maketitle
\authornotes
\pdfbookmark[0]{ReSightDrive}{paper}

\begin{abstract}
Video-generation-based world-action models (WAMs) extend pretrained video generators to autonomous driving by jointly predicting future scenes and ego trajectories.
However, inaccurate imagined futures can mislead trajectory generation, while repeated trajectory samples for the same scene vary substantially in driving quality.
We propose \textbf{ReSightDrive}, an end-to-end driving system integrating an efficient world-action model with two new post-training methods: imagination-swap distillation (ISD) and learning from disagreement (LfD).
ISD is designed to transfer planning guidance from a teacher conditioned on recorded future observations to the student. Rather than imitating human or teacher trajectories, ISD distills the teacher's planning behavior within the student's own generation process, improving planning with the student's imagined futures.
To generate high-quality trajectories more consistently, we present LfD, which learns from within-scene disagreement. It uses reward contrasts to guide policy updates while preserving their relative strength across scenes.
ReSightDrive achieves \textbf{state-of-the-art} performance among comparable WAMs on the NAVSIM dataset.
It scores 92.7 PDMS on navtest and 43.5 EPDMS on navhard, and incorporating SimScale data raises these scores to 93.3 and 51.9.
Our model also achieves strong performance on PhysicalAI-AV and WOD-E2E, demonstrating its generality across driving datasets.

\end{abstract}

\section{Introduction}
\label{sec:intro}

\begin{figure}[!t]
\centering
\includegraphics[width=\linewidth]{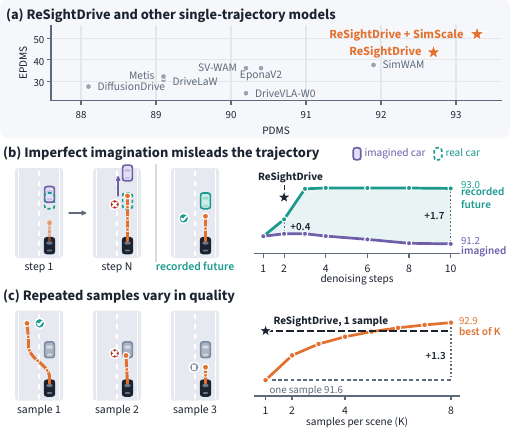}
\caption{\textbf{ReSightDrive and the two limitations it addresses.} (a) Models that output a single trajectory, with PDMS on navtest and EPDMS on navhard. (b, c) PDMS of the base model on navtest over denoising steps with its imagined or the recorded future (b), and for the best of $K$ samples per scene (c). Stars mark ReSightDrive, and the schematics are illustrative.}
\label{fig:motivation}
\end{figure}

Video-generation-based world-action models (WAMs) adapt pretrained video generators to jointly predict future scenes and ego trajectories~\cite{drivewam,driveva,simwam}.
Video pretraining provides priors over scene dynamics, allowing anticipated changes in the environment to inform trajectory generation.
This connection between future prediction and planning offers a promising foundation for autonomous driving.
However, its effectiveness depends on how the model uses its imagined futures and how consistently it generates trajectories that satisfy safety and progress objectives.

Imperfect imagined futures can mislead planning through the future representations used to refine trajectories.
To examine this interaction, we compare planning with imagined futures and recorded future observations under the same model and paired initial noise (\cref{fig:motivation}b).
This diagnostic shows that replacing imagined futures with recorded futures substantially improves planning.
Additional denoising improves performance with recorded futures but offers little benefit with imagined ones.
These results motivate transferring the planning benefit of recorded futures to trajectory generation under the model's own imagination.

Planning quality can also vary across repeated trajectory samples for the same scene.
This variation appears as a gap between single-sample and oracle best-of-$K$ performance (\cref{fig:motivation}c): the model can produce high-scoring trajectories, but not consistently.
Reward-based post-training can narrow this gap, but two issues must be addressed.
First, scene difficulty alone cannot identify informative reward contrasts: samples from a difficult scene may all receive similarly low rewards.
Second, GRPO's per-scene advantage standardization~\cite{grpo} assigns comparable scales to small and large reward contrasts, obscuring their relative strength across scenes.
These issues motivate learning from within-scene disagreement while preserving the relative strength of reward contrasts across scenes, so that the model generates high-quality trajectories more consistently.

In this paper, we propose \textbf{ReSightDrive}, an end-to-end driving system combining an efficient world-action model with complementary post-training.
Our model couples video and trajectory denoising in one transformer, enabling trajectory generation to draw on evolving representations of future scenes.
Building on this model, imagination-swap distillation (ISD) uses a frozen copy of the model as a teacher that sees recorded futures during training.
The student learns the teacher's planning behavior at its own noisy trajectory states, while retaining its imagined futures.
Learning from disagreement (LfD) selects informative scenes through within-scene reward disagreement and preserves the relative strength of these contrasts using an advantage scale shared across scenes.
ReSightDrive achieves state-of-the-art performance among comparable WAMs on NAVSIM, and further gains with SimScale data~\cite{simscale} highlight its potential to benefit from larger datasets.
Strong results on PhysicalAI-AV~\cite{physicalai} and WOD-E2E~\cite{wode2e} also demonstrate our model's generality.
Our contributions are summarized as follows:
\begin{itemize}[leftmargin=*,label=$\bullet$,itemsep=1pt,topsep=2pt]
    \item We propose ReSightDrive, an end-to-end driving system that combines a world-action model with two complementary post-training methods, substantially advancing the state of the art among comparable WAMs on NAVSIM.
    \item We present imagination-swap distillation, which uses recorded futures during training to guide trajectory denoising at matched states, improving planning under imagined futures.
    \item We develop learning from disagreement, which preserves within-scene reward contrasts from scene selection through policy optimization, reducing the gap between single-sample and oracle best-of-$K$ planning.
\end{itemize}

\section{Related work}
\label{sec:related}

\begin{figure*}[t]
    \centering
    \includegraphics[width=\textwidth]{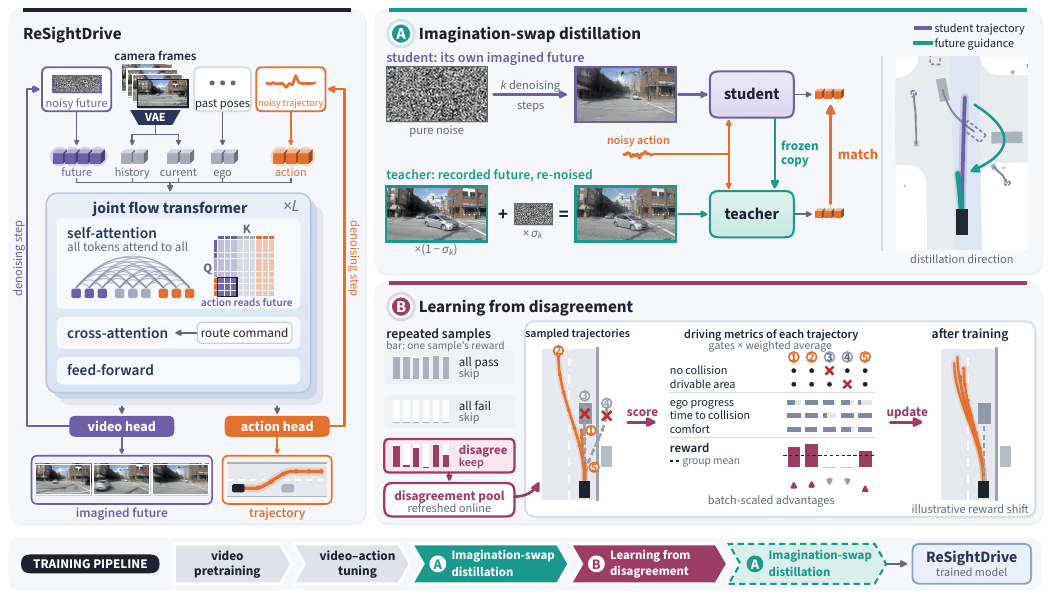}
    \caption{\textbf{Overview of ReSightDrive.} A joint video-action model is refined through (A) imagination-swap distillation and (B) learning from disagreement. The bottom row shows the training pipeline, with final ISD marked by a dashed block.}
    \label{fig:method}
\end{figure*}

\paragraph{World-action models for autonomous driving.}
World-action models extend end-to-end driving~\cite{transfuser,uniad,diffusiondrive} by connecting future scene modeling with trajectory planning.
Latent-WAM learns spatially informed latent dynamics~\cite{latentwam}, while WA-JEPA uses predictive video representations~\cite{wajepa} and DriveVLA-W0 augments VLA training with future-image prediction~\cite{drivevlaw0}.
In contrast, video-generation-based methods adapt pretrained video generators to learn future-video prediction and trajectory planning together~\cite{drivewam,driveva}.
Within this family, DriveVA couples video and trajectory denoising in one transformer~\cite{driveva}, whereas SimWAM and SV-WAM use attention masks to remove inference-time dependence on future-video tokens~\cite{simwam,svwam}.
Despite these advances, the latter two models trail candidate-scoring planners such as DrivoR on navhard~\cite{drivor}.
These designs govern future access, but effective planning also requires using imperfect imagined futures and generating high-quality trajectories consistently.
ReSightDrive addresses both through complementary post-training of a compact coupled model.

\paragraph{Privileged supervision and self-distillation.}
Privileged supervision transfers training-only information to deployable models~\cite{lupi}, including privileged scene state in Learning by Cheating~\cite{lbc}.
Similarly, OPSD guides student-generated language sequences with reference solutions~\cite{opsd}, while FIRE-VLA uses ground-truth driving trajectories as privileged context~\cite{firevla}.
Visual context also supports video denoising, with OPSD-V constructing cleaner teacher caches from real-video history~\cite{opsdv}.
Future observations also guide control, where PFD distills action corrections into a current-only manipulation policy~\cite{pfd} and PlanWAM distills a future-aware posterior into a history-conditioned prior for predicting future representations~\cite{planwam}.
However, these approaches do not directly supervise trajectory denoising while the student generates its own future video.
Our method instead queries a frozen model copy with recorded future observations at matched trajectory states and noise levels.
Matching the resulting trajectory features improves planning while preserving the student's imagined futures.

\paragraph{Reward-based post-training.}
Beyond privileged supervision, reward-based post-training refines VLA, diffusion, and world-action driving policies~\cite{recogdrive,diffusiondrivev2,simwam}, with SimVTA additionally supervising video prediction using simulator-rendered futures~\cite{simvta}.
Language modeling also informs sample selection and update scaling.
DAPO filters groups with no binary reward variation~\cite{dapo}, while REINFORCE++ uses global advantage normalization~\cite{reinforcepp}.
Dr.~GRPO, by contrast, removes reward-standard-deviation normalization~\cite{drgrpo}.
With continuous driving rewards, however, difficult scenes may yield nearly identical rewards, and binary success can conceal differences in trajectory quality.
Moreover, per-scene standardization can give weak and strong reward contrasts comparable influence.
Our method therefore selects scenes using within-scene reward disagreement for group-relative optimization~\cite{grpo,flowgrpo}.
To retain the relative strength of these comparisons, it uses an advantage scale shared across scenes, promoting more consistent generation of high-quality trajectories.

\section{Method}
\label{sec:method}

This section introduces the overall framework of ReSightDrive, as shown in~\cref{fig:method}. The framework enables world-action models to better leverage their imagined future scenes for planning and enhances the consistency of high-quality trajectory generation from a single sample.
We first build a joint video-action model, which allows trajectory generation to use predicted future-scene information during denoising (Section~\ref{sec:wam}).
We next propose imagination-swap distillation (ISD), a mechanism that employs a frozen teacher conditioned on recorded futures to guide the student, whose planning depends on its own imagined futures (\cref{sec:isd}).
Finally, we introduce learning from disagreement (LfD), a technique that targets scenes with large reward differences across sampled trajectories and reinforces higher-reward candidates to stabilize high-quality trajectory generation (Section~\ref{sec:rl}). These two complementary post-training methods jointly boost single-sample planning performance.

\subsection{Joint video-action model}
\label{sec:wam}

To make future-scene prediction effectively support planning, trajectory generation needs direct access to the predicted scene information.
We therefore couple video and trajectory denoising.
Each trajectory update can then read the future-video representation as it evolves.
This design also provides a basis for ISD.
The model can learn planning priors from recorded futures while still relying on its own imagined futures for planning at inference.

A shared Transformer $f_\theta$ jointly denoises future-video latents $z$ and ego trajectories $a$ (\cref{fig:method}).
Full bidirectional self-attention allows information exchange at every layer.
Trajectory inputs and outputs use dedicated projections.

Context $c$ includes historical camera-frame latents, a clean current-frame latent, past ego poses, and a route command supplied through cross-attention.
Trajectory $a\in\mathbb{R}^{T\times3}$ contains one pose per future step, with position $(x_t,y_t)$ and heading $\psi_t$ in row $a_t$.
Poses are expressed relative to the current ego pose before normalization.

We jointly train both tasks with rectified flow~\cite{flowmatching,rectifiedflow}, corrupting ground-truth trajectories and corresponding future-video latents at a shared noise level $\sigma\in[0,1]$:
\begin{equation}
a_\sigma = (1-\sigma)\,a + \sigma\,\epsilon_a,
\quad
z_\sigma = (1-\sigma)\,z + \sigma\,\epsilon_z,
\label{eq:corruption}
\end{equation}
where $\epsilon_a$ and $\epsilon_z$ are independent standard Gaussian noise, and the shared noise level aligns both denoising stages.
Conditioned on $(a_\sigma,z_\sigma,\sigma,c)$, the model predicts trajectory and video flow velocities $v^a_\theta$ and $v^z_\theta$ and minimizes
\begin{equation}
\begin{aligned}
\mathcal{L}_{\mathrm{VA}}
&= \lambda_a\,\operatorname{MSE}\!\left(v^a_\theta,\epsilon_a-a\right) + \operatorname{MSE}\!\left(v^z_\theta,\epsilon_z-z\right),
\end{aligned}
\label{eq:sft}
\end{equation}
where $\lambda_a$ weights trajectory supervision relative to video supervision, and $\operatorname{MSE}$ averages squared errors over each modality's predicted elements.

To improve fitting of high-noise states early in sampling, we use a shifted noise distribution~\cite{sd3}, drawing $u$ uniformly from $[0,1]$ and setting
\begin{equation}
\sigma = \frac{s\,u}{1+(s-1)\,u},
\label{eq:shift}
\end{equation}
where $s>1$ is the shift parameter.
At inference, the same transformation defines the noise schedule for joint integration from Gaussian noise at $\sigma=1$ to $0$ using $N$ Euler steps.
We denormalize the trajectory for evaluation and can decode future-video latents into frames.

\subsection{Imagination-swap distillation}
\label{sec:isd}

In video-generation-based WAMs, imperfect imagined futures can mislead trajectory generation.
To improve planning under imagined futures, we propose imagination-swap distillation (ISD).
A frozen teacher conditioned on recorded futures supervises the student's trajectory features at matched trajectory states and noise levels.
The student retains its own imagined future to learn better planning under inference conditions.

In target denoising step, it replaces the imagined future with recorded future latents $z^\star$ re-noised to the current noise level $\sigma_k$:
\begin{equation}
\tilde z_{\sigma_k}
= (1-\sigma_k)\,z^\star
+ \sigma_k\,\epsilon_z^{(k)},
\label{eq:swap}
\end{equation}
where $\epsilon_z^{(k)}$ is standard Gaussian noise.
Normal and swapped rollouts share weights, context, schedule, and initial noise, but their trajectory states subsequently evolve independently.
Later swaps draw fresh Gaussian noise.
Let $\hat a$ and $\hat a^{\mathrm{swap}}$ denote their trajectories, and $R(\cdot)$ the driving score in $[0,1]$.
The imagination gap measures their mean score difference after $N$ steps:
\begin{equation}
I_N = \mathbb{E}\!\left[
R(\hat a^{\mathrm{swap}})-R(\hat a)
\right],
\label{eq:imgap}
\end{equation}
where the expectation is taken over evaluation scenes and sampling noise.

\begin{figure}[t]
\centering
\includegraphics[width=\linewidth]{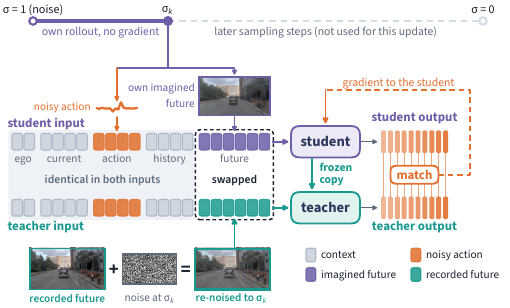}
\caption{\textbf{Imagination-swap distillation.} The student matches a frozen teacher's trajectory features at matched trajectory states and noise levels. The teacher uses recorded futures, while the student retains its imagined future.}
\label{fig:flow_isd}
\end{figure}

At the start of distillation, we freeze a copy of the model as the teacher (\cref{fig:flow_isd}).
The student rolls out without gradient tracking to obtain trajectory state $a^S_{\sigma_k}$ and imagined future $z^S_{\sigma_k}$.
Student and teacher share $a^S_{\sigma_k}$, $c$, and $\sigma_k$, but use $z^S_{\sigma_k}$ and $\tilde z_{\sigma_k}$ as their respective future inputs.

For trajectory token $t$, let $h^S_t,h^T_t\in\mathbb{R}^D$ denote student and teacher features immediately before the output head.
Within the ISD objective, the squared matching error between these features is normalized by the mean squared feature magnitude of each teacher token:
\begin{equation}
\mathcal{L}_{\mathrm{ISD}} =
\frac{1}{T}\sum_{t=1}^{T}
\frac{
D^{-1}\big\|h^S_t-\operatorname{sg}[h^T_t]\big\|_2^2
}{
\max\!\left(D^{-1}\|h^T_t\|_2^2,\,\varepsilon\right)
},
\label{eq:isd}
\end{equation}
where $\operatorname{sg}$ stops gradients and $\varepsilon$ bounds the denominator away from zero for numerical stability.
The loss is averaged over the mini-batch and applied only at the final denoising step.
Rollout states and teacher features are detached; gradients through the student's features update the model.

\subsection{Learning from disagreement}
\label{sec:rl}

After addressing planning quality under imagined futures, we focus on consistently generating high-quality trajectories with a single sample.
Higher- and lower-reward trajectories coexist within a scene, showing that better trajectories are available but not generated consistently.
We develop learning from disagreement (LfD) to turn these within-scene reward differences into a training signal that reinforces higher-reward trajectories.

\begin{figure}[t]
\centering
\includegraphics[width=\linewidth]{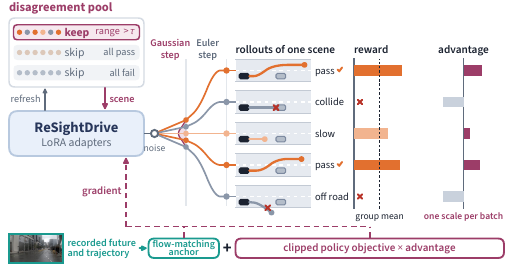}
\caption{\textbf{Learning from disagreement.} Scenes are selected by within-scene reward differences. Rewards are centered within each scene and scaled across the batch to preserve the relative strength of these differences during policy optimization.}
\label{fig:flow_lfd}
\end{figure}

For $K$ independent samples from a scene, the sample-selection gap $H_K$ compares the best reward with the mean single-sample reward:
\begin{equation}
H_K = \mathbb{E}\!\left[
\max_{1\leq k\leq K}R(\hat a_k)
-\frac{1}{K}\sum_{k=1}^{K}R(\hat a_k)
\right],
\label{eq:hitgap}
\end{equation}
where the expectation is taken over scenes and sampling noise.
The observed gap (\cref{fig:motivation}c) motivates selecting scenes by reward disagreement and using a shared advantage scale to incorporate quality differences into policy updates (\cref{fig:flow_lfd}).

Selecting difficult, low-score scenes alone does not ensure useful training signals.
LfD instead uses within-scene reward differences measured with the deployed ODE sampler.
For scene $j$, we sample $K$ trajectories, compute normalized driving rewards $r^{\mathrm{ODE}}_{j,k}$, and measure their range as
\begin{equation}
\Delta_j =
\max_{1\leq k\leq K}r^{\mathrm{ODE}}_{j,k}
-
\min_{1\leq k\leq K}r^{\mathrm{ODE}}_{j,k},
\label{eq:disagreement}
\end{equation}
and select scenes with $\Delta_j>\tau$, where $\tau$ is the disagreement threshold.
This exposes higher- and lower-reward behaviors under identical conditions and targets quality differences encountered at inference.
The continuous criterion extends dynamic sampling~\cite{dapo} to driving rewards, retaining informative comparisons even among samples sharing a binary success label.
The pool is periodically refreshed as the model changes.

To retain these contrasts during advantage calculation, LfD uses a shared batch scale~\cite{reinforcepp} instead of per-scene standardization.
The latter rescales each group's rewards to unit variance, giving small and large reward differences comparable advantages.
For $G$ training trajectories of scene $j$, we center rewards on the scene mean $\bar r_j$ to obtain $\delta_{j,i}=r_{j,i}-\bar r_j$.

Let $\mathcal{B}_{\mathrm{live}}$ contain scene groups with non-negligible reward variation across all workers in the current batch.
When this set is nonempty, its centered rewards determine the batch scale:
\begin{equation}
\rho_{\mathcal B} =
\sqrt{
\frac{1}{G|\mathcal{B}_{\mathrm{live}}|}
\sum_{j\in\mathcal{B}_{\mathrm{live}}}
\sum_{i=1}^{G}\delta_{j,i}^{\,2}
}.
\label{eq:batch_scale}
\end{equation}

An exponential moving average smooths $\rho_{\mathcal B}$ across updates; applying the floor $\rho_{\min}$ gives the shared denominator $\rho$.
Each trajectory retains its scene-specific baseline and uses this denominator:
\begin{equation}
A_{j,i} =
\operatorname{clip}\!\left(
\frac{\delta_{j,i}}{\rho},\,-\kappa,\,\kappa
\right),
\label{eq:advantage}
\end{equation}
where $\kappa$ limits the absolute advantage, and groups with negligible reward variation receive zero advantage.
Before clipping, this shared denominator preserves the relative magnitudes of centered reward differences across scenes.

LfD optimizes flow trajectories with stochastic transitions~\cite{flowgrpo} and a clipped group-relative policy objective~\cite{grpo}.
During training, the first trajectory transition is Gaussian, while the final transition and video integration remain deterministic.
A supervised flow-matching anchor on both streams uses recorded trajectories and future video to constrain reward optimization.

\section{Experiments}
\label{sec:exp}

\begin{table*}[t]
\centering
\small
\setlength{\tabcolsep}{6pt}
\renewcommand{\arraystretch}{0.95}
\caption{\textbf{Performance on NAVSIM navtest (PDMS).} Baselines are from their papers. C/L denote camera/lidar; $^\dagger$ denotes SimScale training~\cite{simscale}. Bold marks the best score per column.}
\label{tab:main}
\begin{tabular}{l|llc|ccccc|>{\columncolor{black!4}}c}
\toprule
Type & Method & Venue & Input & NC & DAC & EP & TTC & Comf. & \textbf{PDMS} \\
\midrule
\multirow{2}{*}{Conventional planners} & TransFuser~\cite{transfuser} & TPAMI'23 & 3C+L & 97.7 & 92.8 & 79.2 & 92.8 & \textbf{100.0} & 84.0 \\
 & DiffusionDrive~\cite{diffusiondrive} & CVPR'25 & 3C+L & 98.2 & 96.2 & 82.2 & 94.7 & \textbf{100.0} & 88.1 \\
\midrule
\multirow{2}{*}{Vision-language-action} & DriveVLA-W0~\cite{drivevlaw0} & ICLR'26 & 1C & 98.7 & 99.1 & 83.3 & 95.3 & 99.3 & 90.2 \\
 & ReCogDrive~\cite{recogdrive} & ICLR'26 & 1C & 97.9 & 97.3 & 87.3 & 94.9 & \textbf{100.0} & 90.8 \\
\midrule
\multirow{2}{*}{Latent world model} & EponaV2~\cite{eponav2} & arXiv'26 & 1C & 98.6 & 97.9 & 84.8 & 95.7 & \textbf{100.0} & 90.4 \\
 & WA-JEPA~\cite{wajepa} & arXiv'26 & 4C & \textbf{99.5} & 98.3 & 85.0 & 97.7 & \textbf{100.0} & 91.8 \\
\midrule
\multirow{8}{*}{Video-generation WAM} & DriveLaW~\cite{drivelaw} & CVPR'26 & 1C & 99.0 & 97.1 & 81.3 & 96.7 & \textbf{100.0} & 89.1 \\
 & Metis~\cite{metis} & arXiv'26 & 1C & 98.3 & 97.1 & 83.4 & 94.7 & \textbf{100.0} & 89.1 \\
 & DriveWAM~\cite{drivewam} & NeurIPS'26 & 1C & 98.3 & 98.1 & 84.3 & 95.2 & \textbf{100.0} & 90.1 \\
 & SV-WAM~\cite{svwam} & arXiv'26 & 6C & 98.6 & 98.6 & 83.9 & 95.1 & \textbf{100.0} & 90.2 \\
 & DriveVA~\cite{driveva} & ECCV'26 & 1C & 99.2 & 97.5 & 83.5 & \textbf{98.7} & \textbf{100.0} & 90.9 \\
 & SimWAM~\cite{simwam} & arXiv'26 & 1C & 98.5 & 99.1 & 86.5 & 96.1 & 99.8 & 91.9 \\
\arrayrulecolor{black!22}\cmidrule{2-10}\arrayrulecolor{black}
 & \cellcolor{black!7} \textbf{ReSightDrive} & \cellcolor{black!7}  & \cellcolor{black!7} 1C & \cellcolor{black!7} 99.3 & \cellcolor{black!7} 99.4 & \cellcolor{black!7} 85.9 & \cellcolor{black!7} 97.6 & \cellcolor{black!7} \textbf{100.0} & \cellcolor{black!7} 92.7 \\
 & \cellcolor{black!7} \textbf{ReSightDrive}$^\dagger$ & \cellcolor{black!7}  & \cellcolor{black!7} 1C & \cellcolor{black!7} 99.2 & \cellcolor{black!7} \textbf{99.5} & \cellcolor{black!7} \textbf{87.4} & \cellcolor{black!7} 97.4 & \cellcolor{black!7} \textbf{100.0} & \cellcolor{black!7} \textbf{93.3} \\
\bottomrule
\end{tabular}
\end{table*}

\begin{figure*}[t]
\centering
\includegraphics[width=\textwidth]{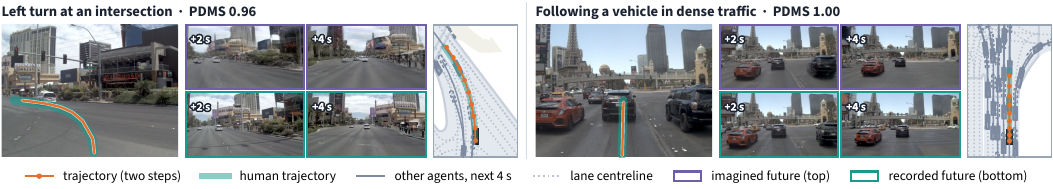}
\caption{\textbf{Trajectories and imagined futures on two navtest scenes.} Front-camera views, imagined and recorded futures, and trajectories in bird's-eye view.}
\label{fig:showcase}
\end{figure*}

\subsection{Setup}
\label{sec:setup}

\paragraph{Datasets and metrics.}
The base ReSightDrive model is trained on NAVSIM navtrain and navval (103{,}288 scenes).
Evaluation uses PDMS and one-stage non-reactive EPDMS on navtest (12{,}146 scenes), and official two-stage EPDMS on navhard (5{,}912 scenes)~\cite{navsim,navsimv2}.
ReSightDrive$^\dagger$ additionally uses 166{,}758 SimScale scenes with reactive agents in base-model training and post-training~\cite{simscale}.
Separate models are trained on PhysicalAI-AV~\cite{physicalai} and WOD-E2E~\cite{wode2e}.
PhysicalAI-AV evaluation uses DriveWAM's 1{,}000 test clips~\cite{drivewam}, measuring ADE and FDE at 3 and 4\,s.
On WOD-E2E, models are trained on the training split and refined with reinforcement learning on the validation split, following SimWAM~\cite{simwam}.
The official test server reports ADE at 3 and 5\,s and rater feedback score (RFS).

\paragraph{Implementation.}
The shared transformer in ReSightDrive is initialized with pretrained Wan2.2-TI2V-5B weights~\cite{wan}.
For NAVSIM experiments, the model takes the current image and three past images from a single front-facing camera, three past ego poses, and a route command as input.
It jointly predicts eight future video frames and a trajectory of ego poses at 0.5\,s intervals with two denoising steps.
The main NAVSIM results use an input resolution of $704\times384$, while ablations and analyses use $352\times192$ unless otherwise specified.
Starting from a base model briefly fine-tuned on scenes where it scores below the human trajectory, post-training applies ISD, LfD, and a final ISD stage.
LfD averages the weights of three training runs~\cite{modelsoups}, and ReSightDrive$^\dagger$ omits the final ISD stage.
The model generates one trajectory with two Euler denoising steps, requiring 395\,ms at high resolution and 162\,ms at low resolution on one H20 GPU.
The largest experiment was performed using a cluster of 32 NVIDIA H20 GPUs.
Unless otherwise stated, variants within each ISD or LfD ablation share three training seeds and are evaluated with three inference seeds.
Results aggregate these runs without selecting the best-performing seed.

\subsection{Main results}
\label{sec:exp_main}

\begin{table*}[tp]
\centering
\small
\setlength{\tabcolsep}{1.6pt}
\caption{\textbf{NAVSIM navhard two-stage EPDMS.} Stage 1 uses real scenes; Stage 2 uses synthetic follow-ups with reactive agents. Baselines are from their papers, except DriveLaW, evaluated from released weights in EponaV2~\cite{eponav2}. Notation follows \cref{tab:main}.}
\label{tab:main_navhard}
\begin{tabular}{l|ccccccccc|ccccccccc|>{\columncolor{black!4}}c}
\toprule
 & \multicolumn{9}{c|}{Stage 1} & \multicolumn{9}{c|}{Stage 2} & \\[-1pt]
Method & NC & DAC & DDC & TLC & EP & TTC & LK & HC & EC & NC & DAC & DDC & TLC & EP & TTC & LK & HC & EC & \textbf{EPDMS} \\
\midrule
DiffusionDrive~\cite{diffusiondrive} {\scriptsize (3C+L)} & 96.8 & 86.0 & 98.8 & 99.3 & 84.0 & 95.8 & 96.7 & 97.6 & 79.6 & 80.1 & 72.8 & 84.4 & 98.4 & 85.9 & 76.6 & 46.4 & 96.3 & 72.8 & 27.5 \\
DiffusionDrive$^\dagger$~\cite{simscale} {\scriptsize (3C)} & 97.4 & 88.7 & 99.3 & 99.3 & 82.8 & 96.9 & 98.0 & 97.3 & 59.6 & 86.4 & 72.1 & 92.9 & 98.5 & \textbf{92.1} & 80.6 & 60.8 & 95.4 & 31.9 & 32.6 \\
\midrule
DriveVLA-W0~\cite{drivevlaw0} {\scriptsize (1C)} & 96.8 & 83.3 & 99.0 & 99.6 & 84.6 & 95.3 & 96.4 & 97.6 & 78.2 & 76.8 & 64.3 & 79.9 & 98.3 & 89.2 & 75.0 & 46.8 & 95.8 & 53.1 & 24.4 \\
\midrule
EponaV2~\cite{eponav2} {\scriptsize (1C)} & 97.3 & 90.7 & 99.4 & \textbf{100.0} & 83.3 & \textbf{97.3} & 97.3 & 97.6 & 60.9 & 83.6 & 78.0 & 88.0 & \textbf{98.9} & 86.0 & 80.3 & 50.1 & 96.1 & 52.0 & 36.1 \\
\midrule
DriveLaW~\cite{drivelaw} {\scriptsize (1C)} & 97.3 & 89.1 & 99.2 & 99.6 & 84.3 & 97.1 & 96.2 & \textbf{97.8} & 67.6 & 82.5 & 67.6 & 83.5 & 98.1 & 84.8 & 78.5 & 45.8 & \textbf{96.4} & 57.3 & 30.6 \\
Metis~\cite{metis} {\scriptsize (1C)} & 96.6 & 87.8 & 99.0 & 99.3 & 84.5 & 95.6 & 97.8 & \textbf{97.8} & 77.8 & 79.6 & 73.3 & 84.9 & 97.8 & 85.8 & 76.6 & 47.7 & 95.4 & 75.3 & 32.2 \\
SV-WAM~\cite{svwam} {\scriptsize (6C)} & 96.6 & 94.9 & 98.8 & 99.8 & 82.5 & 96.9 & 97.1 & \textbf{97.8} & \textbf{84.4} & 82.9 & 75.8 & 84.3 & 98.0 & 82.1 & 79.1 & 48.2 & \textbf{96.4} & \textbf{80.1} & 36.1 \\
SimWAM~\cite{simwam} {\scriptsize (1C)} & \textbf{98.0} & 92.0 & 99.7 & 99.6 & 83.8 & 96.2 & 97.3 & \textbf{97.8} & 71.6 & 81.8 & 78.6 & 87.3 & 98.4 & 86.3 & 78.6 & 49.5 & 96.3 & 69.9 & 37.6 \\
\arrayrulecolor{black!22}\midrule\arrayrulecolor{black}
\rowcolor{black!7} \textbf{ReSightDrive} {\scriptsize (1C)} & 97.3 & \textbf{98.3} & 99.7 & \textbf{100.0} & 83.9 & 96.9 & \textbf{98.2} & \textbf{97.8} & 70.3 & 86.5 & 80.5 & 86.9 & 98.8 & 87.3 & 83.1 & 50.5 & 96.2 & 59.2 & 43.5 \\
\rowcolor{black!7} \textbf{ReSightDrive}$^\dagger$ {\scriptsize (1C)} & 97.6 & 98.1 & \textbf{100.0} & 99.6 & \textbf{86.1} & 97.2 & 98.0 & \textbf{97.8} & 70.1 & \textbf{92.4} & \textbf{84.4} & \textbf{95.2} & 98.0 & 90.7 & \textbf{87.4} & \textbf{67.6} & 94.5 & 33.0 & \textbf{51.9} \\
\bottomrule
\end{tabular}
\end{table*}

\Cref{tab:main,tab:main_navhard} compare ReSightDrive with conventional planners, vision-language-action models, latent world models, and video-generation WAMs under single-trajectory inference.
With real-data training, ReSightDrive reaches 92.7 navtest PDMS and 43.5 navhard EPDMS, exceeding SimWAM, the strongest baseline in both comparisons, by 0.8 and 5.9 points, respectively.
Adding SimScale raises the scores to 93.3 and 51.9, the highest among the compared methods.

With a single front camera, ReSightDrive also surpasses four-camera WA-JEPA by 0.9 navtest PDMS and six-camera SV-WAM by 7.4 navhard EPDMS.
Compared with DiffusionDrive using three cameras and lidar, the gains reach 4.6 PDMS and 16.0 EPDMS.

The advantage over SimWAM is accompanied by stronger safety scores at comparable progress.
In navhard's reactive second stage, no-collision and time-to-collision improve by 4.7 and 4.5 points, respectively, while first-stage drivable-area compliance improves by 6.3 points.
On navtest, no-collision and time-to-collision increase by 0.8 and 1.5 points.
\Cref{fig:showcase} illustrates the generated trajectories and imagined futures.

\subsection{Ablation studies}
\label{sec:exp_stages}

We evaluate the individual and combined effects of ISD and LfD on planning performance and scene-level outcomes, and examine their key design choices.
Base-model ablations are provided in the appendix.

\begin{figure}[tb]
\centering
\includegraphics[width=\linewidth]{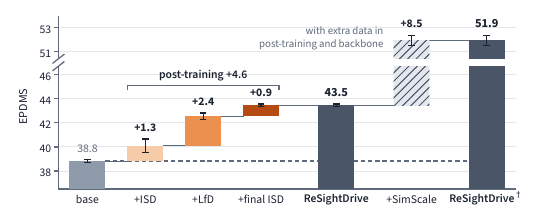}
\caption{\textbf{Post-training gains on navhard.} The first three increments show successive stages; SimScale compares the real- and mixed-data configurations. Error bars show inference-seed SD, or training-seed SD after final ISD; the dashed line marks the base model.}
\label{fig:roadmap}
\end{figure}

\paragraph{Complementary post-training.}
The high-resolution base model reaches 91.6 navtest PDMS and 38.8 navhard EPDMS, already exceeding the compared baselines on navhard; post-training adds 4.6 navhard points (\cref{fig:roadmap}).
At low resolution (\cref{tab:pipeline}), LfD provides most of the navtest improvement and substantially improves navhard, while ISD adds navhard gains both before and after LfD.
Combining all three stages achieves the highest navhard EPDMS while retaining most of the navtest gains, demonstrating their complementary effects.

\begin{table}[tb]
\centering
\small
\caption{\textbf{Post-training stage ablation.} Checked stages run in order. Scores are mean $\pm$ SD over three inference seeds. Hit denotes near-best hit rate (defined in the text).}
\label{tab:pipeline}
\setlength{\tabcolsep}{2.2pt}
\begin{tabular}{ccc@{\hspace{5pt}}cccc}
\toprule
\multicolumn{3}{c}{Stages, in order} & \multicolumn{3}{c}{navtest} & navhard \\
\cmidrule(lr){1-3}\cmidrule(lr){4-6}\cmidrule(lr){7-7}
ISD & LfD & ISD & PDMS & EPDMS & Hit (\%) & EPDMS \\
\midrule
\xmark & \xmark & \xmark & 90.80{\scriptsize\,$\pm$\,0.08} & 90.75{\scriptsize\,$\pm$\,0.08} & 93.1 & 34.98{\scriptsize\,$\pm$\,0.34} \\
\cmark & \xmark & \xmark & 90.96{\scriptsize\,$\pm$\,0.03} & 90.82{\scriptsize\,$\pm$\,0.04} & 93.2 & 36.47{\scriptsize\,$\pm$\,0.68} \\
\xmark & \cmark & \xmark & 92.03{\scriptsize\,$\pm$\,0.02} & \textbf{91.66}{\scriptsize\,$\pm$\,0.01} & \textbf{97.3} & 39.02{\scriptsize\,$\pm$\,0.32} \\
\xmark & \cmark & \cmark & 92.03{\scriptsize\,$\pm$\,0.01} & 91.64{\scriptsize\,$\pm$\,0.03} & 97.2 & 40.06{\scriptsize\,$\pm$\,0.21} \\
\cmark & \cmark & \xmark & \textbf{92.06}{\scriptsize\,$\pm$\,0.04} & 91.61{\scriptsize\,$\pm$\,0.04} & 97.1 & 40.70{\scriptsize\,$\pm$\,0.42} \\
\cmark & \cmark & \cmark & \textbf{92.06}{\scriptsize\,$\pm$\,0.01} & 91.58{\scriptsize\,$\pm$\,0.04} & 96.9 & \textbf{41.67}{\scriptsize\,$\pm$\,0.19} \\
\bottomrule
\end{tabular}
\end{table}

To assess planning consistency, we classify navhard scenes as solved, partly solved, or unsolved when all, some, or none of three sampled trajectories reach EPDMS 50.
LfD more often resolves partly solved scenes, while ISD causes fewer regressions on solved scenes.

\begin{figure}[tb]
\centering
\includegraphics[width=\linewidth]{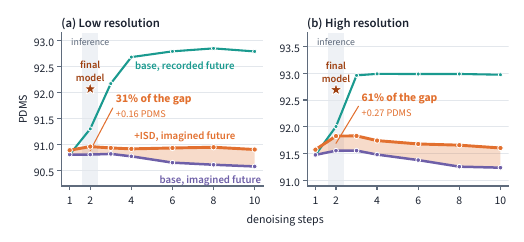}
\caption{\textbf{Planning with imagined and recorded futures on navtest.} Shading marks initial ISD gains, grey marks two-step inference, and stars mark the final model. Both resolutions are shown.}
\label{fig:isd_gap}
\end{figure}

\paragraph{Planning with imagined futures.}
The base model benefits from additional denoising steps with recorded futures, but not with its own imagined futures (\cref{fig:motivation}b).
At two steps, ISD improves PDMS with imagined futures by 31\% and 61\% of the base model's imagination gap at low and high resolution, respectively (\cref{fig:isd_gap}).
After the full pipeline, two-step planning with imagined futures exceeds the base model's performance with recorded futures.

\Cref{tab:isd} compares ISD with supervised fine-tuning (SFT) under matched scenes, learning rates, and update counts.
SFT on human trajectories brings little gain, while fitting trajectories from the privileged teacher lowers scores on both benchmarks.
ISD outperforms both baselines on navhard across all three training seeds.
Query states are listed as teacher/student, with S denoting student rollouts and GT re-noised ground truth.
Using another log's future or mismatched query states degrades performance.
Using the same GT state for both branches (GT/GT) restores performance from GT/S to a level comparable to S/S, showing that aligned states need not come from student rollouts. We retain S/S to supervise states encountered during student generation.

\begin{table}[tb]
\centering
\small
\setlength{\tabcolsep}{2.8pt}
\caption{\textbf{ISD ablation.} $\Delta$ denotes improvement over the base model. Results average three training seeds. Shading marks the default setting.}
\label{tab:isd}
\begin{tabular}{@{}lllcccc@{}}
\toprule
 & Future & & \multicolumn{2}{c}{navtest} & \multicolumn{2}{c}{navhard} \\
\cmidrule(lr){4-5}\cmidrule(lr){6-7}
Training & log & State & PDMS & $\Delta$ & EPDMS & $\Delta$ \\
\midrule
\multicolumn{3}{@{}l}{Base model} & 90.80 & -- & 34.98 & -- \\
\midrule
SFT, human & -- & -- & 90.85 & {\color{black!55}$+$0.05} & 35.12 & {\color{black!55}$+$0.14} \\
SFT, teacher & same & -- & 90.50 & {\color{black!55}$-$0.30} & 34.41 & {\color{black!55}$-$0.57} \\
\rowcolor{black!7} ISD & same & S/S & 90.96 & {\color{black!55}$+$0.16} & 36.29 & {\color{black!55}$+$1.31} \\
\midrule
ISD & other & S/S & 88.56 & {\color{black!55}$-$2.24} & 32.83 & {\color{black!55}$-$2.15} \\
ISD & same & GT/S & 88.26 & {\color{black!55}$-$2.54} & 28.74 & {\color{black!55}$-$6.24} \\
ISD & same & GT/GT & 90.88 & {\color{black!55}$+$0.08} & 36.39 & {\color{black!55}$+$1.41} \\
\bottomrule
\end{tabular}
\end{table}

\begin{figure}[t]
\centering
\includegraphics[width=\linewidth]{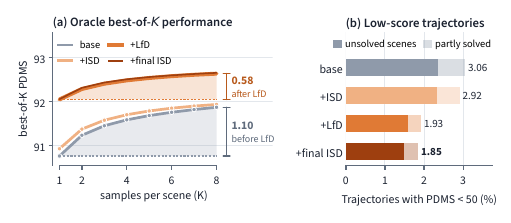}
\caption{\textbf{Trajectory quality on navtest.} Eight samples per scene at low resolution: (a) oracle best-of-$K$ PDMS; (b) fraction below PDMS 50 by scene class.}
\label{fig:bestofk}
\end{figure}

\paragraph{Learning from disagreement.}
\label{sec:exp_rl}
Near-best hit rate (\textit{Hit} in \cref{tab:pipeline}) measures the fraction of eight trajectory samples per scene within one PDMS point of that scene's best sample.
LfD increases this rate from 93\% to 97\%.
In \cref{fig:bestofk}a, it roughly halves the gap between oracle best-of-eight and average single-sample PDMS, while its single-sample score exceeds the pre-LfD best-of-eight score.
The fraction of samples below PDMS 50 also falls by one third (\cref{fig:bestofk}b), indicating improved quality and consistency.
Initial ISD produces a smaller upward shift in the best-of-$K$ curve with little change in Hit.

The disagreement pool with a shared advantage scale outperforms uniform and low-score sampling on both benchmarks (\cref{tab:rl}).
Per-group normalization also lowers navhard EPDMS, supporting a shared scale that preserves reward differences across scenes.
Advantage attribution for the starting policy shows that our setting assigns more weight to safety-gate differences, whereas the alternatives emphasize differences among safe trajectories.
Consistent with this shift, the alternatives achieve higher progress but lower no-collision scores.
A higher disagreement threshold selects scenes with larger reward contrasts.
Raising it from 0.05 to 0.10 improves navhard EPDMS by 2.62 points but lowers navtest EPDMS by 0.35 points.
We use 0.05 to balance performance across benchmarks.

\begin{table}[t]
\centering
\small
\setlength{\tabcolsep}{3.5pt}
\caption{\textbf{LfD scene pool and advantage scale.} Scores average three training seeds without weight averaging; shading marks our setting.}
\label{tab:rl}
\begin{tabular}{llccc}
\toprule
 & & \multicolumn{2}{c}{navtest} & navhard \\
\cmidrule(lr){3-4}\cmidrule(lr){5-5}
Scene pool & Adv.\ scale & PDMS & EPDMS & EPDMS \\
\midrule
\multicolumn{2}{l}{Base model} & 90.80 & 90.75 & 34.98 \\
\midrule
Uniform & batch & 91.74 & 91.46 & 37.38 \\
Low score & batch & 91.70 & 90.31 & 34.43 \\
Disagreement, $>0.05$ & group & 91.54 & 91.05 & 33.47 \\
\rowcolor{black!7} Disagreement, $>0.05$ & batch & \textbf{91.98} & \textbf{91.55} & 39.61 \\
Disagreement, $>0.10$ & batch & 91.78 & 91.20 & \textbf{42.23} \\
\bottomrule
\end{tabular}
\end{table}

\subsection{Scaling and additional datasets}
\label{sec:extensions}

\begin{figure}[tb]
\centering
\includegraphics[width=\linewidth]{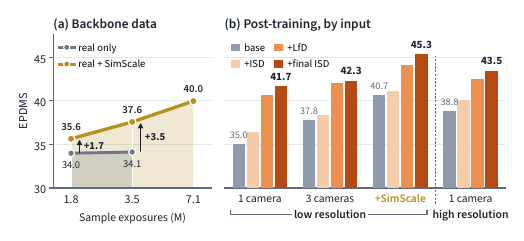}
\caption{\textbf{Training data and input scaling on navhard.} (a) Backbone training, counting repeated sample exposures. (b) Four configurations across post-training stages, using real data only. SimScale scenes are used only for backbone training.}
\label{fig:gains}
\end{figure}

\paragraph{Training data and inputs.}
Doubling backbone updates on real data yields little improvement, whereas increasing exposure to real and SimScale scenes improves both benchmarks (\cref{fig:gains}a).
The mixed-data backbone retains its advantage after post-training on real data.
Across all four configurations, ISD improves navhard EPDMS before and after LfD (\cref{fig:gains}b).
Higher resolution and three-camera input improve planning, at approximately $2.4\times$ latency and $3\times$ visual tokens, respectively.

Adding synthetic scenes during LfD at low resolution mainly improves navhard's reactive stage.
With synthetic post-training data, final ISD offers little benefit or lowers scores; ReSightDrive$^\dagger$ therefore omits this stage.
ReSightDrive$^\dagger$ exceeds the real-data model by 8.5 navhard points (\cref{fig:roadmap}), with differences in both training data and schedules.

\paragraph{Additional driving datasets.}
On PhysicalAI-AV, the base model achieves lower ADE and FDE at both horizons than SimWAM, using two rather than ten denoising steps (\cref{tab:datasets}).
On WOD-E2E, reward fine-tuning yields higher test RFS than SimWAM with reinforcement learning despite slightly higher 3-second ADE.

\begin{table}[tb]
\centering
\small
\setlength{\tabcolsep}{4pt}
\caption{\textbf{PhysicalAI-AV and WOD-E2E results.} PhysicalAI-AV scores average three base-model training runs. On WOD-E2E, $^\ast$ denotes reward fine-tuning with RFS on the validation split.}
\label{tab:datasets}
\begin{tabular}{lcccc}
\toprule
\multicolumn{5}{l}{\textit{PhysicalAI-AV test (1{,}000 clips)}} \\
Method & ADE$_{3s}\downarrow$ & FDE$_{3s}\downarrow$ & ADE$_{4s}\downarrow$ & FDE$_{4s}\downarrow$ \\
\midrule
DriveWAM~\cite{drivewam} & 0.47 & 1.35 & 0.83 & 2.47 \\
SimWAM~\cite{simwam} & 0.40 & 1.08 & 0.69 & 1.96 \\
ReSightDrive & \textbf{0.37} & \textbf{1.04} & \textbf{0.65} & \textbf{1.91} \\
\midrule
\multicolumn{5}{l}{\textit{WOD-E2E test}} \\
Method & ADE$_{3s}\downarrow$ & ADE$_{5s}\downarrow$ & RFS$\uparrow$ & \\
\midrule
SimWAM$^\ast$~\cite{simwam} & \textbf{1.21} & \textbf{2.68} & 7.84 & \\
ReSightDrive$^\ast$ & 1.29 & 2.69 & \textbf{8.02} & \\
\bottomrule
\end{tabular}
\end{table}

\section{Conclusion}
\label{sec:conclusion}

ReSightDrive achieves state-of-the-art performance among comparable WAMs on NAVSIM without elaborate architectural modifications.
We proposed ISD to improve planning with imagined futures through recorded-future guidance, and developed LfD to generate high-quality trajectories more consistently through within-scene disagreement.
Training with SimScale data further improves performance, particularly on the challenging navhard benchmark.
Future work will explore stronger video generators to improve the model's understanding of physical-world dynamics. We will also investigate faster multi-camera planning to broaden scene coverage while reducing computational cost.

\pdfbookmark[1]{LLM Usage Statement}{llm}
\section*{LLM Usage Statement}
Claude (Anthropic) and ChatGPT (OpenAI) were used throughout this work. They assisted with developing code for training, evaluation and result analysis, revising plotting scripts for all figures, polishing text in all sections, and performing literature searches.
The authors oversaw the research, validated all code, numbers and manuscript content, and bear full responsibility for this paper.

{
    \pdfbookmark[1]{References}{references}
    \small
    \bibliographystyle{ieeenat_fullname}
    \bibliography{refs}
}

\clearpage
\appendix
\raggedbottom
\twocolumn[{\pdfbookmark[0]{Appendix}{appendices}\centering\Large\bfseries Appendix\par\vspace{1em}}]
\section{Implementation details}
\label{app:impl}

\Cref{tab:hparams} summarizes the low-resolution, single-camera configuration used for the real-data ablations.
We use normalized NAVSIM scores in $[0,1]$ for rewards and scene selection. Unless specified otherwise, we report PDMS, EPDMS, and their differences in points on a 0--100 scale.
LfD optimizes the clipped PPO objective~\cite{ppo} with LoRA adapters~\cite{lora}.
We average the weights of three independent LfD runs~\cite{modelsoups}.

\paragraph{Training and inference seeds.}
Unless otherwise stated, the ISD and LfD ablations use three training seeds and three inference seeds per trained model.
For comparisons across training runs, we first average over inference seeds within each run.
For comparisons across inference seeds in \cref{tab:pipeline}, we first average over training runs when multiple models are available.
In \cref{tab:pipeline}, the first ISD stage uses training seed 23. We also replicate this stage with seeds 24 and 25.
All three final ISD runs share the same starting checkpoint.
For LfD ablations without weight averaging, we report the mean across runs.

\begin{table*}[tp]
\centering
\small
\caption{\textbf{Low-resolution NAVSIM configuration with real training data.} Batch sizes are global. LR denotes learning rate and EMA denotes exponential moving average.}
\label{tab:hparams}
\renewcommand{\arraystretch}{0.96}
\begin{tabular}{lp{0.744\linewidth}}
\toprule
Setting & Value \\
\midrule
\multicolumn{2}{l}{\textit{Model and sampler}} \\
Initialization & Wan2.2-TI2V-5B \\
Input & front camera $352\times192$, four frames (current and three past), three past ego poses, route command \\
Outputs & eight future frames (two latent frames), ten poses at 0.5\,s \\
Tokens & 3 ego, 66 current-frame, 10 action, 66 history, 132 future \\
Test-time sampler & two Euler steps, flow shift 5, one sample, bf16 \\
\midrule
\multicolumn{2}{l}{\textit{Joint video-action training}} \\
Updates, batch size & 24{,}600, 72 \\
Loss weights & $\lambda_a=0.5$ (action), 1 (video) \\
LR & $10^{-4}$, 738 warm-up updates, cosine decay to 1\%, weight decay 0.01 \\
\midrule
\multicolumn{2}{l}{\textit{Hard replay}} \\
Updates, batch size, LR & 80, 72, $10^{-5}$ with cosine decay to $10^{-6}$ \\
Replay mixture & 75\% of samples from scenes where the model scores at least 0.10 below a valid human trajectory on the 0--1 PDMS scale \\
\midrule
\multicolumn{2}{l}{\textit{Imagination-swap distillation}} \\
Updates, batch size & 200, 32 \\
LR & $2.5\times10^{-6}$, 20 warm-up updates, cosine decay, loss weight increased over 10 updates \\
Supervised step & second of two ($k=1$), final-layer action features, $\varepsilon=10^{-8}$ \\
Scenes before LfD & 95 scenes with swapped PDMS $\geq0.80$ and a gain $>0.03$ on the 0--1 scale \\
Scenes after LfD & all navtrain scenes \\
\midrule
\multicolumn{2}{l}{\textit{Learning from disagreement}} \\
Census & ODE sampler, eight samples per scene, reward range threshold $\tau=0.05$ \\
Pool refresh & every 250 updates, evaluate 2{,}000 new scenes and reassess 2{,}000 existing scenes. Remove scenes with range $<0.01$ and retain at least 512 scenes \\
Rollouts & 32 scenes with $G=8$ rollouts each, SDE noise 0.1 at step one, ODE video updates \\
Advantage & batch RMS over live groups, EMA momentum 0.9, $\rho_{\min}=0.05$, clip $\kappa=5$ \\
Objective & two inner epochs, clip range 0.02, LR $5\times10^{-5}$, anchor $0.1\,(2\mathcal{L}^{\mathrm{FM}}_a+\mathcal{L}^{\mathrm{FM}}_z)$ \\
Adapters & LoRA rank 16 on query, key, value and output projections of self- and cross-attention \\
Updates, seeds & 1{,}000 updates, weights averaged over three runs \\
\bottomrule
\end{tabular}
\end{table*}

\paragraph{High-resolution models.}
Both ReSightDrive models in \cref{tab:main,tab:main_navhard} use a single front camera at $704\times384$, with 264 current-frame, 264 history, and 528 future tokens.
Each receives 80 hard-replay updates, 200 updates per ISD stage, and 1{,}000 LfD updates.
The real-data model predicts ten poses and follows the schedule in \cref{tab:hparams}. The same selection rule yields 199 scenes for its initial ISD stage.
The SimScale model predicts eight poses and uses real and synthetic scenes throughout training. Its backbone receives 24{,}600 updates with a global batch size of 288, compared with 72 for the real-data model.
Its initial ISD pool contains 2{,}447 scenes (526 real and 1{,}921 synthetic).
The real-data model undergoes a final ISD stage. The SimScale model uses the averaged LfD weights directly.
These comparisons therefore reflect differences in data, training schedule, and prediction horizon.

\paragraph{Inference time and memory.}
We measured single-sample latency at $352\times192$ on one NVIDIA H20 in PyTorch eager mode (batch size one, bf16 transformer, FP32 VAE).
We cycled through 16 navtest scenes and timed 100 GPU-synchronized iterations after 10 warm-up iterations.
Median latency from decoded images to a trajectory was 162\,ms, including 57\,ms for image encoding and 101\,ms for two denoising steps. Peak memory usage was 13.4\,GB.
Ten steps increased median latency to 595\,ms. These measurements exclude file I/O and JPEG decoding.

\section{Additional NAVSIM results}
\label{app:epdms}

\Cref{tab:full_pdms,tab:main_epdms,tab:full_navhard} report results for eight ReSightDrive configurations.
We compare with SimWAM on navtest PDMS and navhard EPDMS. Other baselines for these metrics appear in \cref{tab:main,tab:main_navhard}.
\Cref{tab:main_epdms} provides the full navtest EPDMS comparison.
We use PDMS v1.1 and one-stage non-reactive EPDMS v2.2 on navtest. We use the official two-stage aggregate on navhard.

\paragraph{Notation.}
Resolution denotes width $\times$ height per camera. In the input column, C and L denote cameras and lidar.
In the SimScale column, B denotes backbone training only, B+P denotes both backbone training and post-training, and Yes identifies a baseline trained with SimScale.
The Post column lists ISD (I) and LfD (L) in order after hard replay.
All our configurations use two denoising steps and one trajectory sample.
Bold scores identify the high-resolution models in the main tables, which report one decimal place.
Dashes indicate unavailable or inapplicable entries.

\paragraph{Effect of final ISD.}
With real data at high resolution, final ISD raises navhard EPDMS from 42.55 to 43.47 and changes navtest PDMS from 92.78 to 92.70.
At low resolution, navhard EPDMS rises from 40.70 to 41.67 and navtest PDMS remains at 92.06.

\paragraph{Baseline protocols.}
SimWAM reports 37.6 on navhard before policy optimization. Its navtest results come from different configurations, and its training split contains 85{,}109 scenes compared with our 103{,}288.
For the SimScale baselines in \cref{tab:main_epdms}, we computed the sub-scores from released per-scene results~\cite{simscale}. LTF and DiffusionDrive achieve 30.3 and 32.6 navhard EPDMS, respectively.
Methods with test-time selection use a different inference budget. GTRS-Dense scores a fixed trajectory vocabulary and achieves 48.0 navhard EPDMS with SimScale~\cite{simscale}.
DrivoR ranks 64 candidates and achieves 94.6 navtest PDMS and 54.6 navhard EPDMS with SimScale~\cite{drivor}.

\begin{table*}[tp]
\centering
\small
\setlength{\tabcolsep}{2.5pt}
\caption{\textbf{Navtest PDMS.} NC, DAC, and DDC denote no at-fault collisions, drivable-area compliance, and driving-direction compliance. EP, TTC, and C denote ego progress, time to collision, and comfort.}
\label{tab:full_pdms}
\resizebox{\textwidth}{!}{%
\begin{tabular}{lccccccccccc}
\toprule
Method & Input & Resolution & SimScale & Post & NC & DAC & DDC & EP & TTC & C & PDMS \\
\midrule
SimWAM~\cite{simwam} & 1C & $672\times384$ & No & -- & 98.5 & 99.1 & -- & 86.5 & 96.1 & 99.8 & 91.9 \\
\midrule
\multicolumn{12}{l}{\textit{ReSightDrive configurations}} \\
ReSightDrive & 1C & $352\times192$ & No & ILI & 99.12 & 99.13 & 98.62 & 85.40 & 97.09 & 100.00 & 92.06 \\
ReSightDrive & 3C & $352\times192$ & No & ILI & 99.27 & 99.26 & 98.80 & 85.49 & 97.72 & 100.00 & 92.45 \\
ReSightDrive & 1C & $352\times192$ & B & ILI & 99.35 & 99.41 & 98.77 & 86.36 & 97.67 & 100.00 & 92.90 \\
ReSightDrive & 1C & $352\times192$ & B+P & IL & 99.28 & 99.37 & 98.73 & 85.76 & 97.55 & 100.00 & 92.57 \\
ReSightDrive & 1C & $352\times192$ & B+P & ILI & 99.29 & 99.36 & 98.74 & 85.22 & 97.75 & 100.00 & 92.42 \\
ReSightDrive & 3C & $352\times192$ & B+P & ILI & 99.28 & 99.67 & 98.92 & 85.99 & 97.91 & 100.00 & 92.96 \\
ReSightDrive & 1C & $704\times384$ & No & ILI & 99.31 & 99.37 & 98.64 & 85.95 & 97.65 & 100.00 & \textbf{92.70} \\
ReSightDrive & 1C & $704\times384$ & B+P & IL & 99.22 & 99.54 & 98.70 & 87.43 & 97.41 & 100.00 & \textbf{93.28} \\
\bottomrule
\end{tabular}}
\end{table*}

\begin{table*}[tp]
\centering
\small
\setlength{\tabcolsep}{2.5pt}
\caption{\textbf{Navtest EPDMS.} ReSightDrive uses the one-stage, non-reactive protocol. TLC, LK, HC, and EC denote traffic-light compliance, lane keeping, history comfort, and extended comfort, respectively.}
\label{tab:main_epdms}
\resizebox{\textwidth}{!}{%
\begin{tabular}{lcccccccccccccc}
\toprule
Method & Input & Resolution & SimScale & Post & NC & DAC & DDC & TLC & EP & TTC & LK & HC & EC & EPDMS \\
\midrule
TransFuser~\cite{transfuser} & 3C+L & -- & No & -- & 96.9 & 89.9 & 97.8 & 99.7 & 87.1 & 95.4 & 92.7 & 98.3 & 87.2 & 76.7 \\
DiffusionDrive~\cite{diffusiondrive} & 3C+L & -- & No & -- & 98.2 & 95.9 & 99.4 & 99.8 & 87.5 & 97.3 & 96.8 & 98.3 & 87.7 & 84.5 \\
LTF~\cite{simscale} & 3C & -- & Yes & -- & 98.3 & 95.6 & 99.6 & 99.8 & 87.1 & 97.5 & 97.2 & 98.3 & 88.2 & 84.4 \\
DiffusionDrive~\cite{simscale} & 3C & -- & Yes & -- & 98.5 & 97.1 & 99.6 & 99.8 & 87.5 & 97.7 & 97.9 & 98.3 & 87.4 & 85.9 \\
ReCogDrive~\cite{recogdrive} & 1C & -- & No & -- & 98.3 & 95.2 & 99.5 & 99.8 & 87.1 & 97.5 & 96.6 & 98.3 & 86.5 & 83.6 \\
DriveVLA-W0~\cite{drivevlaw0} & 1C & -- & No & -- & 98.5 & 99.1 & 98.0 & 99.7 & 86.4 & 98.1 & 93.2 & 97.9 & 58.9 & 86.1 \\
EponaV2~\cite{eponav2} & 1C & -- & No & -- & 98.5 & 97.4 & 99.5 & 99.9 & 87.9 & 98.1 & 97.7 & 98.2 & 77.4 & 88.9 \\
WA-JEPA~\cite{wajepa} & 4C & -- & No & -- & -- & -- & -- & -- & -- & -- & -- & -- & -- & 91.7 \\
DriveLaW~\cite{drivelaw} & 1C & -- & No & -- & 98.7 & 96.9 & 99.6 & 99.8 & 87.5 & 98.3 & 97.6 & 98.4 & 77.4 & 88.6 \\
Metis~\cite{metis} & 1C & -- & No & -- & 98.4 & 97.2 & 99.6 & 99.8 & 87.8 & 97.7 & 97.8 & 98.4 & 88.0 & 89.5 \\
SimWAM~\cite{simwam} & 1C & $672\times384$ & No & -- & 98.6 & 98.0 & 99.7 & 99.9 & 87.5 & 98.4 & 97.9 & 98.3 & 84.4 & 90.2 \\
SV-WAM~\cite{svwam} & 6C & -- & No & -- & 98.6 & 98.8 & 99.6 & 99.9 & 86.8 & 98.3 & 97.8 & 98.4 & 88.4 & 91.0 \\
\midrule
\multicolumn{15}{l}{\textit{ReSightDrive configurations}} \\
ReSightDrive & 1C & $352\times192$ & No & ILI & 99.12 & 99.13 & 99.67 & 99.87 & 87.44 & 98.86 & 97.75 & 98.38 & 82.25 & 91.58 \\
ReSightDrive & 3C & $352\times192$ & No & ILI & 99.27 & 99.26 & 99.76 & 99.89 & 87.27 & 99.03 & 98.10 & 98.39 & 82.81 & 91.97 \\
ReSightDrive & 1C & $352\times192$ & B & ILI & 99.35 & 99.41 & 99.75 & 99.89 & 87.93 & 99.08 & 98.30 & 98.37 & 83.63 & 92.49 \\
ReSightDrive & 1C & $352\times192$ & B+P & IL & 99.28 & 99.37 & 99.72 & 99.88 & 87.42 & 99.10 & 98.16 & 98.38 & 81.00 & 91.93 \\
ReSightDrive & 1C & $352\times192$ & B+P & ILI & 99.29 & 99.36 & 99.73 & 99.89 & 86.90 & 99.14 & 98.11 & 98.38 & 80.18 & 91.70 \\
ReSightDrive & 3C & $352\times192$ & B+P & ILI & 99.28 & 99.67 & 99.80 & 99.90 & 87.44 & 99.18 & 98.34 & 98.38 & 83.43 & 92.56 \\
ReSightDrive & 1C & $704\times384$ & No & ILI & 99.31 & 99.37 & 99.71 & 99.90 & 87.58 & 99.12 & 97.75 & 98.37 & 83.27 & \textbf{92.15} \\
ReSightDrive & 1C & $704\times384$ & B+P & IL & 99.22 & 99.54 & 99.70 & 99.90 & 88.98 & 99.04 & 98.01 & 98.38 & 82.35 & \textbf{92.62} \\
\bottomrule
\end{tabular}}
\end{table*}

\begin{table*}[tp]
\centering
\small
\setlength{\tabcolsep}{2.5pt}
\caption{\textbf{Two-stage navhard EPDMS.} S1 uses real scenes and S2 uses synthetic continuations with reactive agents. Stage reports EPDMS for each stage. Combined gives the official aggregate.}
\label{tab:full_navhard}
\resizebox{\textwidth}{!}{%
\begin{tabular}{lcccccccccccccccc}
\toprule
Method & Input & Resolution & SimScale & Post & Eval. & NC & DAC & DDC & TLC & EP & TTC & LK & HC & EC & Stage & Combined \\
\midrule
SimWAM~\cite{simwam} & 1C & $672\times384$ & No & -- & S1 & 98.0 & 92.0 & 99.7 & 99.6 & 83.8 & 96.2 & 97.3 & 97.8 & 71.6 & -- & 37.6 \\
 &  &  &  &  & S2 & 81.8 & 78.6 & 87.3 & 98.4 & 86.3 & 78.6 & 49.5 & 96.3 & 69.9 & -- &  \\
\midrule
\multicolumn{17}{l}{\textit{ReSightDrive configurations}} \\
ReSightDrive & 1C & $352\times192$ & No & ILI & S1 & 97.23 & 97.46 & 99.56 & 99.56 & 84.37 & 96.74 & 98.77 & 97.78 & 71.41 & 85.19 & 41.67 \\
 &  &  &  &  & S2 & 84.29 & 78.78 & 87.69 & 98.62 & 86.46 & 80.64 & 49.95 & 96.89 & 56.82 & 48.37 &  \\
ReSightDrive & 3C & $352\times192$ & No & ILI & S1 & 98.19 & 97.01 & 99.78 & 99.56 & 84.22 & 97.95 & 98.64 & 97.78 & 70.02 & 85.73 & 42.30 \\
 &  &  &  &  & S2 & 86.25 & 77.86 & 88.03 & 98.67 & 86.02 & 82.34 & 50.48 & 95.87 & 59.05 & 48.36 &  \\
ReSightDrive & 1C & $352\times192$ & B & ILI & S1 & 97.62 & 98.20 & 99.52 & 99.56 & 84.99 & 97.16 & 98.54 & 97.78 & 70.42 & 86.08 & 45.33 \\
 &  &  &  &  & S2 & 86.71 & 77.07 & 95.22 & 98.97 & 91.91 & 82.92 & 66.03 & 96.22 & 43.29 & 53.02 &  \\
ReSightDrive & 1C & $352\times192$ & B+P & IL & S1 & 97.44 & 98.52 & 99.56 & 99.56 & 84.47 & 96.89 & 98.52 & 97.78 & 70.07 & 86.02 & 53.66 \\
 &  &  &  &  & S2 & 90.67 & 85.88 & 96.92 & 98.54 & 89.59 & 87.19 & 72.39 & 95.95 & 39.58 & 62.74 &  \\
ReSightDrive & 1C & $352\times192$ & B+P & ILI & S1 & 97.41 & 98.32 & 99.47 & 99.56 & 83.95 & 97.06 & 97.90 & 97.78 & 69.33 & 85.49 & 52.32 \\
 &  &  &  &  & S2 & 90.29 & 84.89 & 96.75 & 98.64 & 89.46 & 86.78 & 70.69 & 96.44 & 40.33 & 61.58 &  \\
ReSightDrive & 3C & $352\times192$ & B+P & ILI & S1 & 98.15 & 98.37 & 99.89 & 99.56 & 84.84 & 98.07 & 98.37 & 97.78 & 72.84 & 87.33 & 52.40 \\
 &  &  &  &  & S2 & 90.04 & 85.76 & 95.69 & 98.87 & 90.38 & 86.33 & 66.97 & 95.38 & 39.45 & 60.34 &  \\
ReSightDrive & 1C & $704\times384$ & No & ILI & S1 & 97.26 & 98.35 & 99.65 & 100.00 & 83.91 & 96.89 & 98.22 & 97.78 & 70.27 & 86.06 & \textbf{43.47} \\
 &  &  &  &  & S2 & 86.52 & 80.46 & 86.88 & 98.85 & 87.32 & 83.09 & 50.51 & 96.21 & 59.17 & 50.47 &  \\
ReSightDrive & 1C & $704\times384$ & B+P & IL & S1 & 97.63 & 98.15 & 100.00 & 99.56 & 86.07 & 97.19 & 98.00 & 97.78 & 70.07 & 86.62 & \textbf{51.93} \\
 &  &  &  &  & S2 & 92.41 & 84.37 & 95.20 & 98.03 & 90.74 & 87.41 & 67.64 & 94.50 & 33.04 & 59.86 &  \\
\bottomrule
\end{tabular}}
\end{table*}

\section{PhysicalAI-AV and WOD-E2E}
\label{app:datasets}

\paragraph{PhysicalAI-AV.}
We train Wan2.2-TI2V-5B on approximately 500{,}000 windows for 60{,}000 low-resolution updates (batch size 192, initial learning rate $10^{-4}$, cosine decay) followed by 10{,}000 high-resolution updates.
Following DriveWAM and SimWAM, we derive the route command from the recorded future.
We generate one trajectory in two steps.

We used the original SimWAM code to evaluate its released weights on the same clips (\cref{tab:pai_full}).
Our high-resolution model reduced all four errors relative to ten-step SimWAM for all three seeds.
The mean change in four-second FDE was $-0.071$\,m (paired bootstrap over clips, 95\% CI $[-0.105,-0.036]$\,m).
On braking windows, however, our four-second FDE was 0.06\,m higher.

\begin{table}[t]
\centering
\small
\setlength{\tabcolsep}{3pt}
\caption{\textbf{PhysicalAI-AV test errors in meters.} Reported and released refer to published results and our evaluation of the released weights, respectively. Our results are means over training seeds 23--25 (SD $\leq 0.008$\,m).}
\label{tab:pai_full}
\begin{tabular}{lccccc}
\toprule
Model & Steps & ADE$_{3s}$ & FDE$_{3s}$ & ADE$_{4s}$ & FDE$_{4s}$ \\
\midrule
SimWAM (reported) & 10 & 0.40 & 1.08 & 0.69 & 1.96 \\
SimWAM (released) & 10 & 0.397 & 1.082 & 0.687 & 1.985 \\
SimWAM (released) & 2 & 0.452 & 1.119 & 0.733 & 1.998 \\
Ours, low resolution & 2 & 0.372 & 1.076 & 0.667 & 1.992 \\
Ours, high resolution & 2 & \textbf{0.370} & \textbf{1.044} & \textbf{0.652} & \textbf{1.914} \\
\bottomrule
\end{tabular}
\end{table}

\paragraph{WOD-E2E.}
We fine-tune Wan2.2-TI2V-5B on 297{,}269 samples for 20 epochs (7{,}742 updates, batch size 768, learning rate $10^{-4}$).
The model takes four front-camera frames at $256\times288$ and past ego motion as input. It predicts 20 positions at 4\,Hz over 5\,s in two denoising steps.
We then optimize the rater feedback score (RFS) for 400 updates on 479 validation scenes using eight samples per scene, the batch-level advantage scale of LfD, and no ground-truth anchor.

As in SimWAM, reward fine-tuning and subsequent validation use the same scenes. The validation scores after fine-tuning therefore measure performance on the optimization set.
On the held-out test set, our model achieves a higher RFS than fine-tuned SimWAM (8.02 vs.\ 7.84) with a higher three-second ADE (1.29 vs.\ 1.21\,m). \Cref{tab:wod_full} reports both splits.

\begin{table}[t]
\centering
\small
\setlength{\tabcolsep}{4pt}
\caption{\textbf{WOD-E2E results.} ADE is in meters. $^\ast$ denotes reinforcement learning with RFS on the validation split. We report the mean over three training seeds for our fine-tuned validation result and a single test evaluation with training seed 23.}
\label{tab:wod_full}
\begin{tabular}{llccc}
\toprule
Split & Model & ADE$_{3s}$ & ADE$_{5s}$ & RFS$\uparrow$ \\
\midrule
\multirow{4}{*}{val} & SimWAM & \textbf{0.98} & 2.29 & 7.99 \\
 & SimWAM$^\ast$ & \textbf{0.98} & 2.27 & 8.29 \\
 & Ours & 1.06 & 2.46 & 7.75 \\
 & Ours$^\ast$ & 1.12 & \textbf{2.23} & \textbf{8.86} \\
\midrule
\multirow{3}{*}{test} & SimWAM & 1.22 & 2.69 & 7.77 \\
 & SimWAM$^\ast$ & \textbf{1.21} & \textbf{2.68} & 7.84 \\
 & Ours$^\ast$ & 1.29 & 2.69 & \textbf{8.02} \\
\bottomrule
\end{tabular}
\end{table}

\section{Imagination and sample-selection gaps}
\label{app:gaps}

\paragraph{Paired evaluation.}
We evaluate six low-resolution, single-camera models trained on real data across all 12{,}146 navtest scenes.
All 102 runs use the same implementation, eight future frames, a flow shift of 5, a batch size of 16, bf16 inference, and online VAE encoding.
Normal rollouts use imagined futures. Swapped rollouts use recorded future latents re-noised at each denoising step.
Each pair shares the initial action and video noise. Subsequent swaps use fresh video noise, and the two trajectories evolve independently.

We estimate the imagination gap $I_N$ (\cref{eq:imgap}) from paired inference seeds 0--2 at $N=2$ and $N=10$ steps.
The sample-selection gap $H_8$ (\cref{eq:hitgap}) uses two-step normal rollouts with seeds 0--7.
The two-step normal scores in \cref{tab:gaps_abs} therefore average over more seeds than the paired estimates of $I_2$.
To estimate 95\% confidence intervals for changes in the gaps, we resample the 136 driving logs jointly across conditions (2{,}000 bootstrap replicates).
These intervals quantify variation across logs for fixed checkpoints.

\paragraph{Preregistered criteria.}
We tested whether LfD reduces $H_8$ while preserving $I_2$ and $I_{10}$, and whether subsequent ISD reduces $I_{10}$ while preserving $H_8$.
We required the upper confidence bound to fall below zero for a reduction and the entire interval to lie within the prespecified margin for equivalence.
The margins were $\pm0.10$, $\pm0.15$, and $\pm0.40$ PDMS points for $H_8$, $I_2$, and $I_{10}$, respectively.
Each criterion had to hold both with and without initial ISD.

\begin{table}[t]
\centering
\footnotesize
\caption{\textbf{Change in the sample-selection gap.} Entries give $\Delta H_8$ in navtest PDMS points with 95\% confidence intervals. The three positions indicate initial ISD, LfD, and final ISD, respectively.}
\label{tab:gaps_delta}
\begin{tabular}{lcc}
\toprule
Added & Model (ISD, LfD, ISD) & $\Delta H_8$ \\
\midrule
LfD & \xmark\,\xmark\,\xmark $\rightarrow$ \xmark\,\cmark\,\xmark & $-$0.57 [$-$0.69, $-$0.45] \\
LfD & \cmark\,\xmark\,\xmark $\rightarrow$ \cmark\,\cmark\,\xmark & $-$0.42 [$-$0.52, $-$0.31] \\
ISD & \xmark\,\xmark\,\xmark $\rightarrow$ \cmark\,\xmark\,\xmark & $-$0.10 [$-$0.18, $-$0.02] \\
ISD & \xmark\,\cmark\,\xmark $\rightarrow$ \xmark\,\cmark\,\cmark & $-$0.01 [$-$0.06, +0.03] \\
ISD & \cmark\,\cmark\,\xmark $\rightarrow$ \cmark\,\cmark\,\cmark & +0.01 [$-$0.06, +0.08] \\
\bottomrule
\end{tabular}
\end{table}

\paragraph{Imagination gap.}
LfD increased both normal and swapped ten-step PDMS by approximately 0.9 points. The change in $I_{10}$ met the equivalence criterion for both starting models (\cref{tab:gaps_img}).
At two steps, both estimates of $\Delta I_2$ were $-0.06$, but their lower confidence bounds ($-0.17$) crossed the $-0.15$ margin.
Equivalence at two steps remains inconclusive, so the results do not establish a full double dissociation.

After LfD, ISD reduced $I_{10}$ by 0.12--0.17 points.
The change arose mainly from lower scores with recorded futures. Swapped scores fell from 93.64 to 93.49 and from 93.69 to 93.51, while normal scores changed by $+0.02$ and $-0.05$ (\cref{tab:gaps_abs}).
A smaller gap alone provides insufficient evidence of better planning with imagined futures. We evaluate that outcome directly in \cref{tab:isd_first,tab:extensions}.

\begin{table*}[t]
\centering
\small
\setlength{\tabcolsep}{4pt}
\caption{\textbf{Imagination gaps on navtest.} The left panel reports paired PDMS differences between swapped and normal rollouts. The right panel reports the change after each training stage with 95\% confidence intervals. Stage indicators follow \cref{tab:gaps_delta}.}
\label{tab:gaps_img}
\begin{tabular}{ccccc}
\toprule
ISD & LfD & ISD & $I_2$ & $I_{10}$ \\
\midrule
\xmark & \xmark & \xmark & 0.50 & 2.22 \\
\cmark & \xmark & \xmark & 0.48 & 2.05 \\
\xmark & \cmark & \xmark & 0.44 & 2.11 \\
\xmark & \cmark & \cmark & 0.35 & 1.94 \\
\cmark & \cmark & \xmark & 0.41 & 2.03 \\
\cmark & \cmark & \cmark & 0.37 & 1.91 \\
\bottomrule
\end{tabular}
\hspace{8pt}
\begin{tabular}{lccc}
\toprule
Added & Model & $\Delta I_2$ & $\Delta I_{10}$ \\
\midrule
LfD & \xmark\,\xmark\,\xmark $\rightarrow$ \xmark\,\cmark\,\xmark & $-$0.06 [$-$0.17, +0.05] & $-$0.10 [$-$0.30, +0.11] \\
LfD & \cmark\,\xmark\,\xmark $\rightarrow$ \cmark\,\cmark\,\xmark & $-$0.06 [$-$0.17, +0.03] & $-$0.01 [$-$0.19, +0.18] \\
ISD & \xmark\,\xmark\,\xmark $\rightarrow$ \cmark\,\xmark\,\xmark & $-$0.02 [$-$0.09, +0.05] & $-$0.17 [$-$0.26, $-$0.07] \\
ISD & \xmark\,\cmark\,\xmark $\rightarrow$ \xmark\,\cmark\,\cmark & $-$0.09 [$-$0.14, $-$0.04] & $-$0.17 [$-$0.25, $-$0.09] \\
ISD & \cmark\,\cmark\,\xmark $\rightarrow$ \cmark\,\cmark\,\cmark & $-$0.04 [$-$0.09, +0.00] & $-$0.12 [$-$0.20, $-$0.05] \\
\bottomrule
\end{tabular}
\end{table*}

\begin{table*}[t]
\centering
\small
\caption{\textbf{Absolute navtest scores.} Each entry reports mean PDMS / EPDMS. Two-step normal rollouts use inference seeds 0--7. All other columns use seeds 0--2. Bold marks the highest score for each metric under normal inference.}
\label{tab:gaps_abs}
\begin{tabular}{ccccccc}
\toprule
ISD & LfD & ISD & 2 steps & 2 steps, swap & 10 steps & 10 steps, swap \\
\midrule
\xmark & \xmark & \xmark & 90.77 / 90.70 & 91.30 / 91.11 & 90.58 / 90.45 & 92.79 / 92.61 \\
\cmark & \xmark & \xmark & 90.93 / 90.80 & 91.43 / 91.20 & 90.90 / 90.70 & 92.95 / 92.73 \\
\xmark & \cmark & \xmark & 92.03 / \textbf{91.66} & 92.47 / 92.04 & 91.53 / 91.32 & 93.64 / 93.34 \\
\xmark & \cmark & \cmark & 92.02 / 91.65 & 92.38 / 91.95 & 91.55 / 91.31 & 93.49 / 93.23 \\
\cmark & \cmark & \xmark & 92.04 / 91.59 & 92.48 / 91.98 & \textbf{91.65} / \textbf{91.39} & 93.69 / 93.37 \\
\cmark & \cmark & \cmark & \textbf{92.05} / 91.59 & 92.44 / 91.92 & 91.60 / 91.31 & 93.51 / 93.22 \\
\bottomrule
\end{tabular}
\end{table*}

\paragraph{Sample-selection gap.}
LfD reduced $H_8$ by 0.57 points without initial ISD and by 0.42 points with it (\cref{tab:gaps_delta,tab:gaps}).
Single-sample PDMS increased by 1.1--1.3 points, compared with 0.6--0.7 points for the best of eight.
After LfD, the mean single-sample scores (92.03 and 92.04) exceeded the corresponding best-of-eight scores before LfD (91.87 and 91.93).
Initial ISD reduced $H_8$ by 0.10 points. After LfD, both changes attributable to ISD ($-0.01$ and $+0.01$) met the equivalence criterion.

\begin{table}[tp]
\centering
\small
\setlength{\tabcolsep}{4pt}
\caption{\textbf{Sample-selection gap on navtest.} Single and Best of 8 denote the mean and maximum PDMS over eight samples per scene, averaged across scenes. We compute $H_8$ before rounding.}
\label{tab:gaps}
\begin{tabular}{cccccc}
\toprule
ISD & LfD & ISD & Single & Best of 8 & Best $-$ single \\
\midrule
\xmark & \xmark & \xmark & 90.77 & 91.87 & 1.10 \\
\cmark & \xmark & \xmark & 90.93 & 91.93 & 1.00 \\
\xmark & \cmark & \xmark & 92.03 & 92.57 & 0.54 \\
\xmark & \cmark & \cmark & 92.02 & 92.54 & \textbf{0.53} \\
\cmark & \cmark & \xmark & 92.04 & 92.63 & 0.58 \\
\cmark & \cmark & \cmark & \textbf{92.05} & \textbf{92.65} & 0.60 \\
\bottomrule
\end{tabular}

\end{table}

\paragraph{Sensitivity to the scoring metric.}
Using EPDMS, the two LfD comparisons yielded changes of $-0.67$ and $-0.54$ in $H_8$ and $-0.14$ and $-0.05$ in $I_{10}$.
Both intervals for $\Delta I_{10}$ included zero. The changes in $I_{10}$ after final ISD were $-0.10$ and $-0.07$. Only the first interval excluded zero.
These estimates alone do not establish equivalence.
For extended comfort, each candidate retains its original previous-frame reference. Best-of-eight EPDMS thus approximates the effect of selection because independently selected trajectories may be temporally inconsistent.

\begin{figure}[t]
\centering
\includegraphics[width=\linewidth]{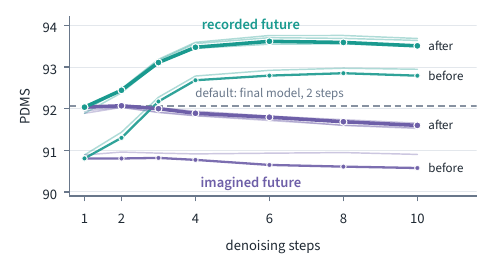}
\caption{\textbf{Denoising steps and navtest PDMS.} Purple and teal indicate imagined and recorded futures, respectively. Bold lines represent the final model, thin solid lines the base model, and faint lines the intermediate models. The dashed line marks the default two-step score with imagined futures.}
\label{fig:steps}
\end{figure}

\paragraph{Number of denoising steps.}
Increasing the step count from two to ten reduced PDMS with imagined futures by 0.06--0.51 points across the six models. The confidence interval excluded zero for five models.
With recorded futures, PDMS increased by 1.07--1.51 points, and all six intervals excluded zero (\cref{fig:steps}).
The gain with recorded futures plateaued at approximately six steps.
The results show that the effect of denoising depends on the future input. The cause of the decline with imagined futures remains uncertain.

\subsection{Replication across distillation seeds}
\label{app:seeds}

The primary gap analysis uses ISD training seed 23. We repeated final ISD from both starting checkpoints with seeds 24 and 25 under the same prespecified protocol (68 additional navtest runs).
For every seed, the confidence interval for $\Delta I_{10}$ lay below zero and the interval for $\Delta H_8$ lay within $\pm0.10$ PDMS points (\cref{tab:seeds}).
Swapped ten-step PDMS decreased by 0.14--0.21 points. Changes under normal inference ranged from $-0.05$ to $+0.02$, with all intervals including zero.
With EPDMS, the mean reduction in $I_{10}$ across seeds was 0.09 points without initial ISD and 0.08 points with it. Both intervals excluded zero.

\begin{table*}[t]
\centering
\small
\setlength{\tabcolsep}{4pt}
\caption{\textbf{Effect of final ISD across training seeds.} Changes are in navtest PDMS points with 95\% confidence intervals from paired resampling of driving logs. Normal and swap refer to ten-step rollouts with imagined and recorded futures, respectively.}
\label{tab:seeds}
\begin{tabular}{lcccc}
\toprule
Contrast & $\Delta H_8$ & $\Delta I_{10}$ & $\Delta$ normal & $\Delta$ swap \\
\midrule
\multicolumn{5}{l}{\textit{ISD after LfD}} \\
seed 23 & $-$0.01 [$-$0.06, +0.03] & $-$0.17 [$-$0.25, $-$0.09] & +0.02 [$-$0.05, +0.10] & $-$0.15 [$-$0.19, $-$0.10] \\
seed 24 & $-$0.03 [$-$0.08, +0.02] & $-$0.16 [$-$0.25, $-$0.07] & +0.02 [$-$0.06, +0.11] & $-$0.14 [$-$0.19, $-$0.09] \\
seed 25 & $-$0.04 [$-$0.08, +0.02] & $-$0.17 [$-$0.26, $-$0.08] & $-$0.00 [$-$0.08, +0.08] & $-$0.17 [$-$0.23, $-$0.12] \\
mean & $-$0.03 [$-$0.07, +0.02] & $-$0.17 [$-$0.25, $-$0.09] & +0.01 [$-$0.06, +0.10] & $-$0.15 [$-$0.20, $-$0.10] \\
\midrule
\multicolumn{5}{l}{\textit{Final ISD after ISD $\rightarrow$ LfD}} \\
seed 23 & +0.01 [$-$0.06, +0.08] & $-$0.12 [$-$0.20, $-$0.05] & $-$0.05 [$-$0.13, +0.03] & $-$0.18 [$-$0.22, $-$0.13] \\
seed 24 & $-$0.02 [$-$0.09, +0.04] & $-$0.11 [$-$0.18, $-$0.04] & $-$0.05 [$-$0.12, +0.04] & $-$0.16 [$-$0.20, $-$0.11] \\
seed 25 & $-$0.03 [$-$0.09, +0.03] & $-$0.17 [$-$0.25, $-$0.09] & $-$0.05 [$-$0.12, +0.04] & $-$0.21 [$-$0.26, $-$0.16] \\
mean & $-$0.01 [$-$0.08, +0.05] & $-$0.13 [$-$0.21, $-$0.06] & $-$0.05 [$-$0.12, +0.03] & $-$0.18 [$-$0.22, $-$0.14] \\
\bottomrule
\end{tabular}
\end{table*}

\section{Scene-level effects of post-training}
\label{app:transitions}

For each navtest scene, we classify the eight two-step samples from inference seeds 0--7 using a success threshold of 50 PDMS points.
A scene is \emph{all-success} if all eight samples succeed, \emph{all-fail} if none succeeds, and \emph{mixed} otherwise.
The navhard analysis in \cref{sec:exp_stages} uses three samples per scene and a threshold of 50 EPDMS points.

LfD converted 74--75\% of mixed scenes and 28--30\% of all-fail scenes to all-success (\cref{tab:transitions}).
Across the three starting points for ISD, the corresponding rates were 8--21\% and at most 1\%.
At a stricter threshold of 80, LfD converted 62\% of mixed scenes and 18--19\% of all-fail scenes. For ISD after LfD, the rates were 16--23\% and 0\%, respectively.

\begin{table*}[t]
\centering
\small
\caption{\textbf{Changes in scene outcomes on navtest.} Fractions give the proportion of each initial class that reached all-success. The final column counts previously all-success scenes in which at least one sample failed after training (regressions).}
\label{tab:transitions}
\begin{tabular}{lccc}
\toprule
Stage & mixed $\to$ all-success & all-fail $\to$ all-success & Regressions \\
\midrule
LfD from base model & 148 / 201 (74\%) & 85 / 285 (30\%) & 30 \\
LfD after ISD & 130 / 173 (75\%) & 79 / 282 (28\%) & 27 \\
ISD from base model & 42 / 201 (21\%) & 0 / 285 (0\%) & 11 \\
ISD after LfD & 15 / 74 (20\%) & 0 / 209 (0\%) & 8 \\
Final ISD after ISD $\rightarrow$ LfD & 6 / 79 (8\%) & 1 / 194 (1\%) & 9 \\
\bottomrule
\end{tabular}
\end{table*}

\begin{figure*}[t]
\centering
\includegraphics[width=\textwidth]{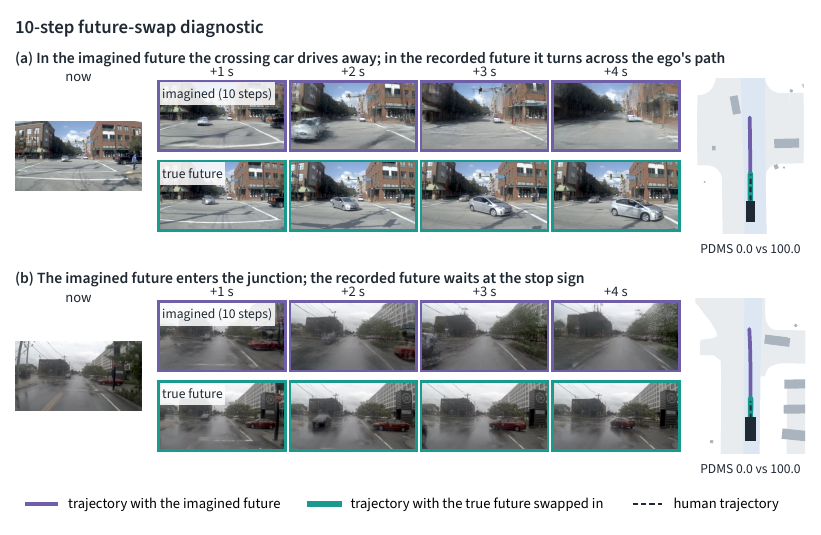}
\caption{\textbf{Paired ten-step rollouts on navtest.} For each scene, the upper row shows the imagined future and the lower row shows the recorded future. The bird's-eye view compares both predictions with the human trajectory. Only the rollout conditioned on the recorded future succeeds in these examples.}
\label{fig:qualitative}
\end{figure*}

\paragraph{Effect of recorded futures.}
For the final model, we also examined scenes where all three paired inference seeds (0--2) failed with imagined futures.
Replacing imagined futures with recorded observations produced at least one successful trajectory in 36 of 197 such scenes at two steps and 171 of 214 at ten steps.
\Cref{fig:qualitative} illustrates two ten-step cases. In one, a vehicle turns across the ego vehicle's path. In the other, the model predicts that the ego vehicle will enter a junction where the driver actually stops.
At two steps, both future conditions failed in both scenes.

\section{Reward attribution for LfD}
\label{app:gradsources}

\paragraph{Driving reward.}
For real scenes, the reward $r$ is the arithmetic mean of PDMS and EPDMS, each normalized to $[0,1]$.
For synthetic SimScale scenes, we use EPDMS alone.
Each NAVSIM metric $m\in\{\mathrm{PDMS},\mathrm{EPDMS}\}$ combines a product of gates with a weighted quality score~\cite{navsim,navsimv2},
\begin{equation}
q^{(m)} = \underbrace{\prod_{\ell\in\mathcal{G}_m} g_\ell^{(m)}}_{M^{(m)}}\,
\underbrace{\sum_{\ell\in\mathcal{S}_m} w_\ell^{(m)}\,s_\ell^{(m)}}_{S^{(m)}},
\label{eq:gated}
\end{equation}
where $\mathcal{G}_m$ indexes the gates and $\mathcal{S}_m$ indexes the quality terms.
Gate values $g_\ell^{(m)}\in\{0,\tfrac12,1\}$ penalize at-fault collisions and drivable-area violations. EPDMS also applies driving-direction and traffic-light penalties.
The quality terms $s_\ell^{(m)}$ measure progress, time to collision, and comfort. EPDMS also measures lane keeping.
The nonnegative weights $w_\ell^{(m)}$ sum to one over the available terms.
To evaluate extended comfort, we use a deterministic trajectory from the same model for the preceding frame when available.

\paragraph{Decomposition of the advantage.}
For two samples $i$ and $j$ from the same scene, we suppress the metric index in \cref{eq:gated} and decompose the score difference into two terms,
\begin{equation}
\begin{aligned}
q_i - q_j &= \tfrac12 (M_i - M_j)(S_i + S_j) \\
          &\quad + \tfrac12 (S_i - S_j)(M_i + M_j),
\end{aligned}
\label{eq:split}
\end{equation}
where the first term captures changes in the gates and the second captures changes in trajectory quality.
We allocate the first term in \cref{eq:split} among individual gates using Shapley values~\cite{shapley} and the second among the weighted sub-scores by linearity.
Averaging over the $G$ samples $j$ (including $j=i$) and the two metrics on real scenes gives contributions $c_{i\ell}$ that satisfy $\sum_\ell c_{i\ell}=r_i-\bar r$.
For the clipped advantage $A_i$, we define each signed contribution $b_{i\ell}$ and its aggregate share $p_\ell$ as
\begin{equation}
\begin{aligned}
b_{i\ell} &=
\begin{cases}
A_i c_{i\ell}/(r_i-\bar r), & r_i\ne\bar r,\\
0, & r_i=\bar r,
\end{cases} \\[2pt]
p_\ell &= \frac{\sum_i|b_{i\ell}|}{\sum_{i,j}|b_{ij}|}.
\end{aligned}
\label{eq:attribution_mass}
\end{equation}
The signed contributions in \cref{eq:attribution_mass} sum to $A_i$. We aggregate their absolute values in \cref{tab:rl_attr} to avoid cancellation between components of opposite signs.
These shares describe the advantage signal. Parameter updates also depend on policy derivatives, ratio clipping, and the flow-matching anchor.

\paragraph{Evaluation protocol.}
We draw eight fresh rollouts per scene from the initial policy using the two-step training sampler with independent video and action noise, a flow shift of 5, and first-step action noise of 0.1.
The disagreement pool contains 7{,}338 scenes, of which 1{,}829 exceed the stricter range threshold of 0.10.
For the low-score and uniform controls, we randomly sample 4{,}096 of 22{,}756 scenes and 8{,}192 of 103{,}288 scenes, respectively.
We compute both official scores and reconstruct each reward from its sub-scores.

For batches of 32 scene groups, we compute the advantage using \cref{eq:batch_scale,eq:advantage}. A group contributes to the shared scale if the root mean square of its centered rewards exceeds $10^{-6}$.
The first batch with an eligible group initializes the moving average. A batch with no eligible groups leaves it unchanged and receives zero advantages.
For offline attribution, we initialize the scale with two shuffled passes and report the third pass using the settings in \cref{tab:hparams}.
The per-group control divides by each group's reward standard deviation.

\begin{table*}[t]
\centering
\small
\setlength{\tabcolsep}{4pt}
\caption{\textbf{Advantage attribution and outcomes after LfD.} The initial-policy columns report shares of absolute attribution mass (\%) and the within-group correlation between advantage and ego progress (EP). Navtest scores and changes in EP and no-collision (NC) are means over three training seeds after 1{,}000 updates. Shares are rounded independently.}
\label{tab:rl_attr}
\begin{tabular}{lcccccccc}
\toprule
& \multicolumn{4}{c}{Initial policy} & \multicolumn{4}{c}{After training} \\
\cmidrule(lr){2-5}\cmidrule(lr){6-9}
Configuration & Gates & EP & Other & $r$(A, EP) & PDMS & EPDMS & $\Delta$EP & $\Delta$NC \\
\midrule
Disagreement pool, range $>0.05$ (default) & 58 & 10 & 33 & +0.00 & 91.98 & 91.55 & +0.4 & +0.11 \\
\quad uniform scenes & 35 & 14 & 51 & +0.07 & 91.74 & 91.46 & +1.8 & $-$0.19 \\
\quad low-score pool & 38 & 21 & 41 & +0.11 & 91.70 & 90.31 & +4.5 & $-$0.79 \\
\quad low-score pool without progress-only groups & 39 & 19 & 42 & +0.08 & 91.99 & 90.70 & +3.9 & $-$0.56 \\
\quad per-group normalization & 20 & 15 & 65 & +0.13 & 91.54 & 91.05 & +4.0 & $-$0.57 \\
\quad PDMS reward, progress weight 10 & 54 & 28 & 19 & +0.03 & 92.43 & 91.12 & +3.4 & $-$0.37 \\
\quad range $>0.10$ & 71 & 9 & 20 & $-$0.04 & 91.78 & 91.20 & $-$1.5 & +0.32 \\
\bottomrule
\end{tabular}
\end{table*}

\paragraph{Effect of scene selection and normalization.}
The gates account for 58\% of the absolute attribution mass with the default disagreement pool, 35--38\% with uniform or low-score sampling, and 20\% with per-group normalization.
Uniform sampling, low-score sampling, and per-group normalization each increase progress by 1.8--4.5 points after training but reduce the no-collision score.
Excluding groups whose rewards vary only through progress yields 35.30 navhard EPDMS for the low-score pool, compared with 39.61 for the default.
Optimizing PDMS alone with a progress weight of 10 yields the highest navtest PDMS (92.43) and only 35.01 navhard EPDMS.

\paragraph{Policy optimization.}
The first action step is stochastic. The final action step and all video steps are deterministic.
We store rollout states without gradients and re-evaluate the stochastic action transition conditional on its stored video state.
For a $10\times3$ trajectory, we average the Gaussian log-density over all 30 coordinates before forming the policy ratio $\exp(\ell_\theta-\ell_{\mathrm{old}})$, where $\ell_\theta$ and $\ell_{\mathrm{old}}$ denote the mean log-densities under the current and rollout policies.
A separate forward pass evaluates the flow-matching anchor on ground-truth actions and video latents with freshly sampled noise.

\section{Additional ISD ablations}
\label{app:isd_ablation}

\subsection{ISD before LfD}
\label{app:isd_first}

\begin{figure*}[t]
\centering
\includegraphics[width=\textwidth]{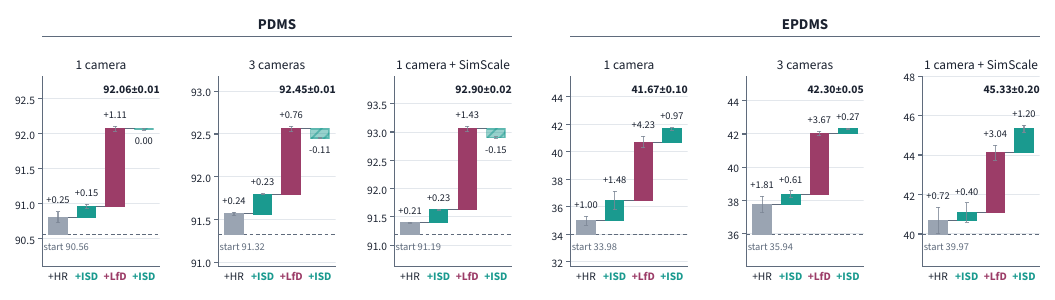}
\caption{\textbf{Changes in planning performance by training stage.} The first three panels show navtest PDMS and the last three show navhard EPDMS. HR denotes hard replay. SimScale data enter only during backbone training. Error bars give the SD across training seeds for final ISD ($n=3$) and initial ISD with three cameras ($n=2$), and across inference seeds 0--2 otherwise.}
\label{fig:gains_full}
\end{figure*}

\Cref{fig:gains_full} shows the contribution of each training stage in three low-resolution configurations with real data for post-training.
LfD accounts for most of the improvement in navtest PDMS. Changes in navtest PDMS at the two ISD stages range from $-0.15$ to $+0.24$ points.
Both ISD stages improve navhard EPDMS in all three configurations.

To isolate the contribution of initial ISD, we compare LfD with and without preceding ISD from the same hard-replay checkpoint (\cref{tab:isd_first}).
We hold the LfD schedule and scene-selection rule fixed and average weights across three LfD runs per condition.
Initial ISD increases navhard EPDMS by 1.68 points with one camera and 1.53 points with three cameras on real data. The gains are 2.43 points with SimScale in backbone training alone and 1.78 points with SimScale throughout. Both navtest metrics change by less than 0.20 points in every setting. We compute differences before rounding.

For the single-camera model trained with SimScale throughout, we evaluated the LfD-only model on navhard with the adapter loaded separately and the ISD+LfD model with the adapter merged.
We exclude the corresponding three-camera comparison because its LfD-only model starts before hard replay.

\begin{table*}[t]
\centering
\small
\caption{\textbf{Effect of ISD before LfD.} Each pair compares LfD alone (\xmark) with ISD followed by LfD (\cmark). Scores are means over inference seeds 0--2. Bold indicates the higher score within each pair.}
\label{tab:isd_first}
\begin{tabular}{lcccc}
\toprule
 & & \multicolumn{2}{c}{navtest} & navhard \\
\cmidrule(lr){3-4}\cmidrule(lr){5-5}
Setting & ISD & PDMS & EPDMS & EPDMS \\
\midrule
\multirow{2}{*}{1 camera, real data} & \xmark & 92.03 & \textbf{91.66} & 39.02 \\
 & \cmark & \textbf{92.06} & 91.61 & \textbf{40.70} \\
\midrule
\multirow{2}{*}{3 cameras, real data} & \xmark & 92.53 & 92.05 & 40.51 \\
 & \cmark & \textbf{92.56} & \textbf{92.09} & \textbf{42.03} \\
\midrule
\multirow{2}{*}{1 camera, SimScale backbone, real post-training} & \xmark & 92.86 & \textbf{92.67} & 41.69 \\
 & \cmark & \textbf{93.05} & 92.62 & \textbf{44.12} \\
\midrule
\multirow{2}{*}{1 camera, SimScale backbone and post-training} & \xmark & 92.49 & \textbf{91.98} & 51.89 \\
 & \cmark & \textbf{92.57} & 91.93 & \textbf{53.66} \\
\bottomrule
\end{tabular}
\end{table*}

\subsection{Scene selection for ISD}
\label{app:isd_pool}

We select scenes according to the increase in PDMS when recorded futures replace imagined futures.
\Cref{tab:isd_pool} compares thresholds of one and three points at a fixed update budget.
Before LfD, the three-point threshold yields higher navtest and navhard EPDMS than the one-point threshold for every paired training seed.
After LfD, the selected pools shrink from 345 to 42 scenes and from 95 to 17 scenes, respectively.
The 17-scene pool yields slightly higher navhard EPDMS than the full navtrain set (41.72 vs.\ 41.67) and slightly lower navtest EPDMS (91.57 vs.\ 91.58).
Neither threshold improves both metrics, so we use all navtrain scenes for final ISD.

\begin{table}[t]
\centering
\small
\setlength{\tabcolsep}{3pt}
\caption{\textbf{Scene selection for ISD.} Entries report navtest / navhard EPDMS. Parentheses give the number of selected scenes. Swap gain is measured in PDMS points. The pre-LfD comparison uses an earlier learning-rate setting.}
\label{tab:isd_pool}
\begin{tabular}{lcc}
\toprule
Scene pool & Before LfD & After LfD \\
\midrule
None (start) & 90.75 / 34.98 & 91.61 / 40.70 \\
Swap gain $>1$ & 90.66 / 36.04 (345) & 91.57 / 41.17 (42) \\
Swap gain $>3$ & \textbf{90.75} / \textbf{36.38} (95) & 91.57 / \textbf{41.72} (17) \\
All navtrain & -- & \textbf{91.58} / 41.67 \\
\bottomrule
\end{tabular}
\end{table}

\subsection{Supervised fine-tuning and ISD after LfD}
\label{app:isd_sft}

We compare supervised fine-tuning (SFT) and ISD on scenes with a swap gain above one PDMS point (\cref{tab:isd_full}).
SFT on human trajectories reduces EPDMS on both benchmarks from both starting checkpoints.
SFT on teacher trajectories yields navhard scores comparable to ISD (39.62--40.22 vs.\ 39.65--40.46), but reduces navtest EPDMS by 0.21--0.31 points.
ISD keeps navtest EPDMS within 0.04 points of its initial value with either action outputs or action features as targets.

\begin{table*}[t]
\centering
\small
\setlength{\tabcolsep}{3.5pt}
\caption{\textbf{Supervision after LfD.} LfD starts immediately after joint video-action training (tuned) or after hard replay (base). SFT uses human trajectories or trajectories generated by the teacher with recorded futures. Scores are mean EPDMS over three training seeds. Bold marks the best result among the adaptation methods.}
\label{tab:isd_full}
\begin{tabular}{lllcccc}
\toprule
 & & & \multicolumn{2}{c}{Tuned + LfD} & \multicolumn{2}{c}{Base + LfD} \\
\cmidrule(lr){4-5}\cmidrule(lr){6-7}
 & Target & Loss on & navtest & navhard & navtest & navhard \\
\midrule
\multicolumn{3}{l}{Starting point} & 91.73 & 39.51 & 91.66 & 39.02 \\
\midrule
\multirow{3}{*}{SFT} & human trajectory & action + video & 91.58 & 38.88 & 91.49 & 38.83 \\
 & teacher trajectory & action + video & 91.46 & 39.62 & 91.35 & 39.97 \\
 & teacher trajectory & action & 91.52 & \textbf{39.96} & 91.37 & 40.22 \\
\midrule
\multirow{2}{*}{ISD} & teacher action output & action & \textbf{91.69} & 39.65 & 91.64 & \textbf{40.46} \\
 & teacher action features & action & \textbf{91.69} & 39.67 & \textbf{91.66} & 40.22 \\
\bottomrule
\end{tabular}
\end{table*}

\subsection{Teacher inputs and supervision timing}
\label{app:isd_design}

Before LfD, matching both networks at a re-noised ground-truth state or at the student's state yields similar navhard EPDMS (36.39 vs.\ 36.29 in \cref{tab:isd}).
When ISD uses all navtrain scenes after LfD, both matched conditions again yield similar scores (\cref{tab:isd_design}).
Changing only the teacher's trajectory state reduces extended comfort from 83.0 to 8.5. This result points to the mismatch between query states as a source of degradation.

After ISD followed by LfD, supplying the teacher with a future from another driving log reduces both scores for every training seed.
Adapting the teacher to clean recorded futures also yields lower scores than the frozen teacher.
With the adapted teacher, supervising the final denoising step gives higher navhard EPDMS than supervising the first step or both steps.

\begin{table}[t]
\centering
\small
\setlength{\tabcolsep}{4pt}
\caption{\textbf{Teacher inputs after LfD.} GT indicates a re-noised ground-truth trajectory. The adapted teacher was fine-tuned on clean recorded futures. Entries give mean EPDMS over three training seeds. Parentheses show the starting scores on navtest / navhard.}
\label{tab:isd_design}
\begin{tabular}{lcc}
\toprule
 & navtest & navhard \\
\midrule
\multicolumn{3}{l}{\textit{From LfD (91.66 / 39.02)}} \\
ISD, default & \textbf{91.64} & 40.06 \\
GT action state, both networks & \textbf{91.64} & \textbf{40.21} \\
GT action state, teacher only & 81.30 & 31.34 \\
\midrule
\multicolumn{3}{l}{\textit{From ISD $\rightarrow$ LfD (91.61 / 40.70)}} \\
ISD, default & \textbf{91.58} & \textbf{41.67} \\
Future of another log & 88.69 & 35.59 \\
Adapted teacher & 91.39 & 41.36 \\
Adapted teacher, both steps & 91.47 & 39.76 \\
Adapted teacher, first step & 91.45 & 38.33 \\
\bottomrule
\end{tabular}
\end{table}

\section{Additional planning examples}
\label{app:showcase}

\begin{figure*}[t]
\centering
\includegraphics[width=\textwidth]{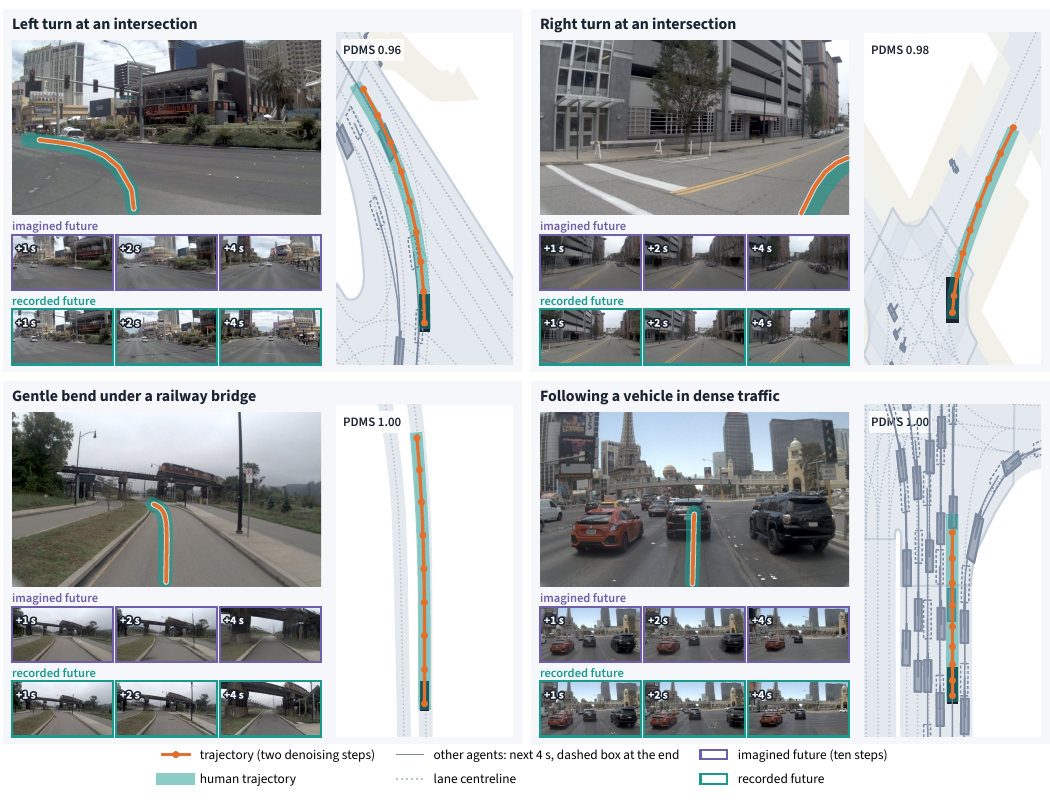}
\caption{\textbf{Trajectories and imagined futures on four navtest scenes.} The camera overlay and bird's-eye view show the two-step prediction (seed 0) and the human trajectory (wide band). PDMS is shown on a 0--1 scale. The paired image rows compare a separate ten-step video rollout with recorded frames at 1, 2, and 4\,s. Dashed boxes mark the positions of other agents after 4\,s.}
\label{fig:showcase_full}
\end{figure*}

\Cref{fig:showcase_full} expands the two examples in \cref{fig:showcase} with a right turn and a gentle bend under a railway bridge.
For each selected scene, two-step PDMS reached at least 0.95 for all three inference seeds (0--2).
These examples illustrate successful plans across different road geometries. \Cref{fig:qualitative} shows complementary failure cases.

\section{Video supervision}
\label{app:design}

We vary the number of observed frames and the presence of a video loss during joint training, retaining future-video tokens and joint sampling in every condition (\cref{tab:design}).
With four observed frames, removing the video loss reduces EPDMS by 5.28 points on navtest and 6.55 on navhard.
With video supervision, removing the three past frames reduces the same scores by 1.33 and 2.00 points, respectively.

\begin{table}[t]
\centering
\small
\setlength{\tabcolsep}{3pt}
\caption{\textbf{Video supervision and observation history.} The frame count includes the current image. A and V denote action and video losses. Scores are means $\pm$ SD over three training seeds, with four inference seeds on navtest.}
\label{tab:design}
\begin{tabular}{llccc}
\toprule
 & & \multicolumn{2}{c}{navtest} & navhard \\
\cmidrule(lr){3-4}\cmidrule(lr){5-5}
Frames & Loss & PDMS & EPDMS & EPDMS \\
\midrule
4 & A + V & \textbf{90.50}$\pm$0.14 & \textbf{90.40}$\pm$0.16 & \textbf{33.77}$\pm$0.19 \\
4 & A & 87.41$\pm$0.24 & 85.12$\pm$0.36 & 27.22$\pm$1.66 \\
1 & A + V & 89.09$\pm$0.16 & 89.07$\pm$0.19 & 31.77$\pm$0.27 \\
1 & A & 85.47$\pm$0.26 & 82.79$\pm$0.40 & 25.52$\pm$0.90 \\
\bottomrule
\end{tabular}
\end{table}

\paragraph{Action-loss weight.}
We evaluated $\lambda_a\in\{0.1,0.5,1,2\}$ with one training seed per setting and four inference seeds on navtest.
The default $\lambda_a=0.5$ gave the highest navtest EPDMS (90.55). Navhard EPDMS varied from 33.51 to 33.98 across settings.

\section{Synthetic data and additional cameras}
\label{app:extensions}

\begin{figure}[t]
\centering
\includegraphics[width=\linewidth]{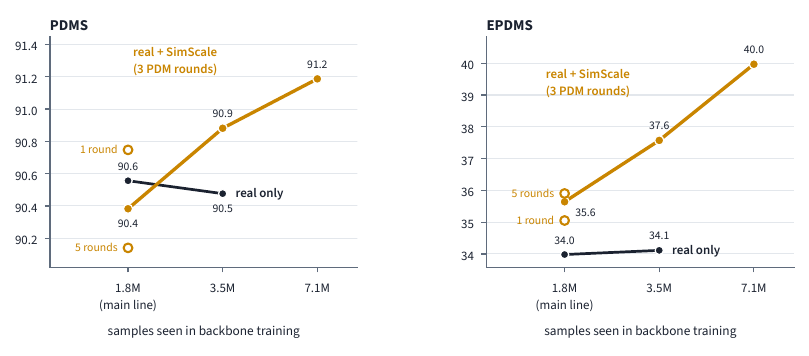}
\caption{\textbf{Training exposure and backbone performance.} The curves compare training on real data alone with training on real data augmented by three rounds of SimScale generation. Additional markers show one and five rounds. The panels report navtest PDMS (left) and navhard EPDMS (right) before post-training.}
\label{fig:datascale}
\end{figure}

\paragraph{Backbone training.}
Training exposure counts every sample processed, including repeated observations.
\Cref{fig:datascale} compares training on 103{,}288 real scenes with training on a mixture that also includes 166{,}758 synthetic scenes from three rounds of SimScale generation~\cite{simscale}.
At the baseline exposure, adding synthetic data increases navhard EPDMS by 1.1--1.9 points across the generation settings, with no improvement in navtest PDMS.
Doubling exposure on real data alone has little effect. With mixed data, both scores increase with exposure, reaching 91.19 navtest PDMS and 39.97 navhard EPDMS at four times the baseline exposure.
At fixed exposure, increasing the number of generation rounds from one to five slightly improves navhard EPDMS but reduces navtest PDMS. We use three rounds in subsequent experiments.

\paragraph{Model configurations.}
\Cref{tab:extensions} compares low-resolution models with different camera inputs and sources of training data.
The three-camera model concatenates the left, front, and right images into a $1056\times192$ input, preserving the resolution of each view.
The mixed-data backbone uses four times the baseline exposure and a different training schedule. It predicts eight poses instead of ten.
The comparisons therefore capture the combined effects of these changes.

\paragraph{Synthetic data in post-training.}
With real scenes throughout post-training, the single-camera model with a mixed-data backbone exceeds its real-data counterpart by 0.84 points on navtest PDMS and 3.66 points on navhard EPDMS.
Applying LfD directly to the mixed-data backbone with real and synthetic scenes yields 53.06 navhard EPDMS and 91.35 navtest EPDMS.
With mixed data throughout, initial ISD raises navhard EPDMS after LfD from 51.89 to 53.66 (\cref{tab:isd_first}).
Final ISD then lowers the score to 52.32, with a decrease for each of the three training seeds.
For three cameras and mixed data throughout, final ISD improves navhard EPDMS by 0.25 points but reduces navtest PDMS and EPDMS by 0.13 and 0.16 points, respectively.

\begin{table*}[t]
\centering
\small
\caption{\textbf{Camera inputs and SimScale data.} Check marks indicate the use of synthetic scenes and the training stages applied from left to right. HR denotes hard replay. The two ISD columns distinguish distillation before and after LfD. Bold marks the best score in each column.}
\label{tab:extensions}
\setlength{\tabcolsep}{4pt}
\begin{tabular}{ccc@{\hspace{8pt}}cccc@{\hspace{8pt}}ccc}
\toprule
 & \multicolumn{2}{c}{SimScale in} & \multicolumn{4}{c}{Stages} & \multicolumn{2}{c}{navtest} & navhard \\
\cmidrule(lr){2-3}\cmidrule(lr){4-7}\cmidrule(lr){8-9}\cmidrule(lr){10-10}
Cameras & backbone & post-training & HR & ISD & LfD & ISD & PDMS & EPDMS & EPDMS \\
\midrule
1 & \xmark & \xmark & \cmark & \cmark & \cmark & \xmark & 92.06 & 91.61 & 40.70 \\
1 & \xmark & \xmark & \cmark & \cmark & \cmark & \cmark & 92.06 & 91.58 & 41.67 \\
3 & \xmark & \xmark & \cmark & \cmark & \cmark & \xmark & 92.56 & 92.09 & 42.03 \\
3 & \xmark & \xmark & \cmark & \cmark & \cmark & \cmark & 92.45 & 91.97 & 42.30 \\
1 & \cmark & \xmark & \cmark & \cmark & \cmark & \xmark & 93.05 & 92.62 & 44.12 \\
1 & \cmark & \xmark & \cmark & \cmark & \cmark & \cmark & 92.90 & 92.49 & 45.33 \\
1 & \cmark & \cmark & \xmark & \xmark & \cmark & \xmark & 92.24 & 91.35 & 53.06 \\
1 & \cmark & \cmark & \cmark & \cmark & \cmark & \xmark & 92.57 & 91.93 & \textbf{53.66} \\
1 & \cmark & \cmark & \cmark & \cmark & \cmark & \cmark & 92.42 & 91.70 & 52.32 \\
3 & \cmark & \cmark & \cmark & \cmark & \cmark & \xmark & \textbf{93.09} & \textbf{92.71} & 52.15 \\
3 & \cmark & \cmark & \cmark & \cmark & \cmark & \cmark & 92.96 & 92.56 & 52.40 \\
\bottomrule
\end{tabular}
\end{table*}

\paragraph{Changes in navhard sub-scores.}

\begin{figure*}[t]
\centering
\includegraphics[width=\textwidth]{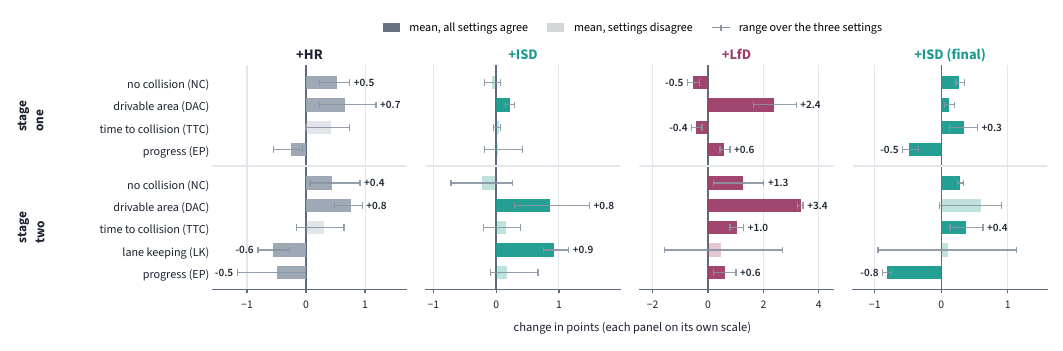}
\caption{\textbf{Changes in navhard sub-scores after each training stage.} Bars show the mean change across three low-resolution configurations with real post-training data. Whiskers show the range. Light bars indicate that the direction of change differs across configurations. Each panel uses its own horizontal scale.}
\label{fig:subscores}
\end{figure*}

\Cref{fig:subscores} reports changes across the three configurations in \cref{fig:gains_full}.
LfD produces the largest gains in drivable-area compliance, averaging 2.4 points in stage one and 3.4 points in stage two.
Under LfD, no-collision and time-to-collision scores fall by 0.5 and 0.4 points in stage one and rise by 1.3 and 1.0 points in stage two.
Initial ISD improves drivable-area compliance and lane keeping in stage two.
Final ISD improves both safety scores in both stages, with a small decrease in progress.

\end{document}